\documentclass[lettersize,journal]{IEEEtran}
\usepackage{amsmath,amsfonts}
\usepackage{amsthm}
\usepackage{algorithmic}
\usepackage{array}
\usepackage[caption=false,font=normalsize,labelfont=sf,textfont=sf]{subfig}
\usepackage{textcomp}
\usepackage{stfloats}
\usepackage{url}
\usepackage{verbatim}
\usepackage{graphicx}
\usepackage{subcaption}
\usepackage{algorithm}
\usepackage{algorithmic}
\usepackage{bm}
\usepackage{xcolor}
\usepackage[table]{xcolor}
\usepackage{makecell}
\usepackage{bbding}
\usepackage{multirow}
\usepackage{booktabs}
\newtheorem{definition}{Definition}
\newtheorem{lemma}{Lemma}
\newtheorem{proposition}{Proposition}
\newtheorem{theorem}{Theorem}
\newtheorem{corollary}{Corollary}
\def\BibTeX{{\rm B\kern-.05em{\sc i\kern-.025em b}\kern-.08em
    T\kern-.1667em\lower.7ex\hbox{E}\kern-.125emX}}
\usepackage{balance}
\begin{document}
\title{A Bayesian Approach to Reference Open-set Label Shift Estimation \\ with Dynamic Adaptation}
\author{Jiawei Hu,~\IEEEmembership{Student Member,~IEEE,}
        Danilo P. Mandic,~\IEEEmembership{Fellow,~IEEE,}
        and Javier A. Barria,~\IEEEmembership{Member,~IEEE}
\thanks{The authors are with the Department of Electrical and Electronic Engineering, Imperial College London, London SW7 2AZ, U.K. (e-mail: j.hu24@imperial.ac.uk; d.mandic@imperial.ac.uk; j.barria@imperial.ac.uk).}}

% \markboth{Journal of \LaTeX\ Class Files,~Vol.~18, No.~9, September~2020}%
% {How to Use the IEEEtran \LaTeX \ Templates}

\maketitle

\begin{abstract}
In real-world deployment, classifiers often encounter simultaneous label shift and previously unseen out-of-distribution (OOD) samples, which can severely bias test time in-distribution (ID) prior estimation and degrade classification performance. To address this challenge, we investigate reference open-set label shift estimation, where an ID classifier and an ID/OOD classifier are jointly employed to estimate the test time ID class priors and OOD proportion without retraining. We propose Reference-OOD-Full Maximum A Posteriori Label Shift (R-OOD-FMAPLS), an adaptive Bayesian framework that jointly models the ID class priors and OOD proportion using a high-dimensional Dirichlet distribution. A maximum a posteriori expectation-maximization (MAP-EM) procedure with adaptive Dirichlet regularization is then developed to iteratively estimate the target class priors, where the Dirichlet hyperparameters are dynamically adjusted to control the shape and concentration of the prior distribution. To address the gradient ascent high computational complexity and unboundedness of hyperparameter optimization, we further develop a linear surrogate function (LSF)-based update scheme that provides efficient closed-form updates by constraining the asymptotic maximizing ray. In addition, we theoretically investigate the sensitivity of the proposed estimator to reference-test OOD distribution mismatch and derive Wasserstein distance-based upper bounds for the estimated ID priors and OOD proportion. Experiments on CIFAR10 and CIFAR100 with near- and far-OOD samples demonstrate that R-OOD-FMAPLS consistently reduces ID prior estimation errors across different label shift conditions and ID/OOD scoring methods, while also improving ID proportion estimation under various experimental settings.
\end{abstract}

\begin{IEEEkeywords}
Label shift, Bayesian inference, out-of-distribution, maximum a posteriori expectation-maximization.
\end{IEEEkeywords}

\vspace{-6pt}
\section{Introduction} \label{Section 1}
\vspace{-2pt}
\subsection{Context and Scope} \label{Section 1-1}
\IEEEPARstart{R}{eliable} classification in practical signal processing systems requires accounting for discrepancies between the statistical characteristics of training and deployment data. In an open deployment environment, such discrepancies may involve both changes in the relative frequencies of known classes and the occurrence of samples from categories absent from the training label space \cite{Storkey2009, Scheirer2013}. Consequently, the observed test data can form a mixture of in-distribution (ID) and out-of-distribution (OOD) samples with unknown mixing proportions and ID class priors. A classifier trained only under the source distribution will then produce posterior probabilities that do not precisely reflect the test ID frequencies and the composition of this ID/OOD mixture. Thus, estimating the underlying test time ID proportions and ID priors from unlabeled observations are therefore an essential step toward adapting classification decisions to the deployment environment.

Label shift provides a tractable model for one aspect of this mismatch: the class prior probability $P(Y)$ changes between the source and test domains, whereas the class-conditional distribution $P(X|Y)$ remains invariant \cite{Moreno-Torres2012}. Under this assumption, a pretrained classifier can be adapted by estimating the test time class priors and reweighting its posterior outputs through Bayes’ rule \cite{Murphy2012, Bishop2006}. However, conventional closed-set label shift estimation assumes the source and test domains share the same label space. This assumption becomes inadequate when the test set contains OOD samples \cite{Garg2022}. In that case, accurately characterizing the test time distribution and improving classifier robustness require estimating both the relative proportions of known classes within the ID population and the overall proportion of OOD samples. These quantities describe different aspects of the test mixture, and both influence the posterior probabilities used for final classification.

The two estimation tasks are statistically coupled through the outputs of two classifiers. An ID classifier assigns probability mass across its known classes even when an input belongs to the unseen category. If these outputs are incorporated into traditional closed-set prior estimation model without accounting for OOD proportion, OOD samples will be incorrectly attributed to known classes, thus distorting the estimated ID prior. Conversely, since the ID/OOD classifier may produce different score distributions across known classes, changes in the ID class prior can alter the overall score distribution even when the OOD proportion remains unchanged. Consequently, estimating the OOD proportion independently of the ID class prior can also be affected by prior change \cite{Jiang2023}. These interactions motivate a joint inference procedure that leverages both ID classification and ID/OOD discrimination information to distinguish intra-class variations within ID classes and changes in the overall ID/OOD composition.

This paper considers the reference open-set label shift setting, where an ID classifier is paired with an ID/OOD classifier constructed using ID data and reference OOD samples. The formulation assumes that the class-conditional distributions remain invariant across source and target domains for all $K+1$ classes, including the aggregate OOD class. Given the soft outputs of both classifiers, the corresponding source priors, and unlabeled target samples, the objective is to jointly estimate the test time ID class prior and overall OOD proportion while keeping both classifiers fixed.

\begin{figure*}[t]
    \centering
    \includegraphics[width=5.6in]{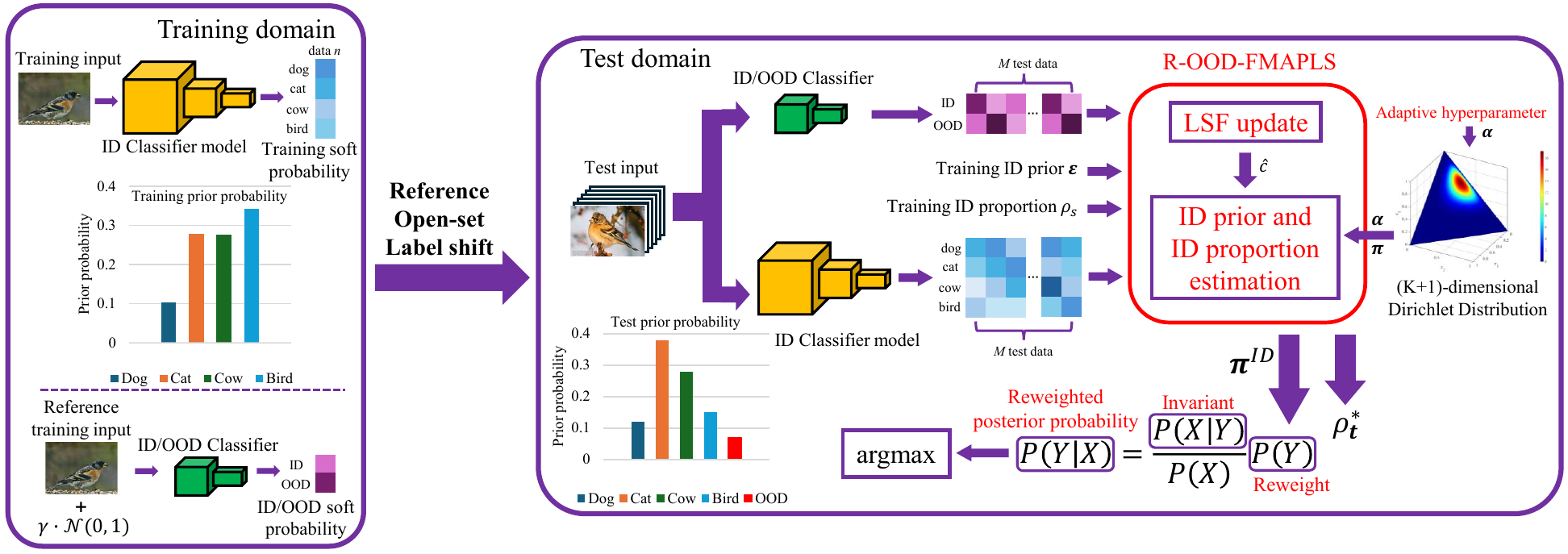} % 设置图片宽度为整页宽度
    \vspace{-6pt}
    \caption{System architecture of the proposed adaptive Bayesian-based open-set label shift estimation framework. The proposed R-OOD-FMAPLS leverages observations from both the ID and the ID/OOD classifiers, and jointly estimates the ID class priors and the overall OOD proportion through high-dimensional Dirichlet modeling and MAP-EM-based inference.}
    \label{Figure1}
    \vspace{-18pt}
\end{figure*}

To achieve the joint estimation, we develop an adaptive Bayesian-based framework termed Reference-OOD-Full Maximum A Posteriori Label Shift (R-OOD-FMAPLS). The proposed framework employs a Dirichlet distribution to jointly model the test time OOD proportion and the ID class priors, while integrating the outputs of ID and ID/OOD classifiers within a unified latent-variable model. A maximum a posteriori-expectation maximization (MAP-EM) procedure \cite{Moon1996} is then used to jointly estimate the test time class priors. During the iterative estimation process, the Dirichlet hyperparameters are adaptively updated to adjust both the prior mean and its concentration. Since the resulting hyperparameter updates do not admit closed-form solutions, we further develop a linear surrogate function (LSF)-based update scheme to enable efficient optimization. The estimated test priors are subsequently used to reweight the classifier outputs on the test data, without retraining either classifier. Fig.~\ref{Figure1} illustrates the overall estimation and posterior-correction framework.

\vspace{-8pt}
\subsection{Related Work} \label{Section 1-2}
\vspace{-2pt}
Closed-set label shift estimation has been studied through likelihood-based inference and distribution matching approaches. Saerens \textit{et al.} \cite{Saerens2002} first developed a EM procedure that estimates target class priors from classifier posterior outputs and adjusts predictions without retraining the classifier. Zhang \textit{et al.} \cite{Zhang2013} further used kernel embeddings to estimate importance weights by matching source and target distributions. Black Box Shift Estimation (BBSE) \cite{Lipton2018} instead exploits the relationship between source domain confusion matrix and target domain predictions, while Regularized Learning under Label Shifts (RLLS) \cite{Azizzadenesheli2019} accounts for uncertainty in importance weight estimation through regularization. Later work revisited and highlighted the effectiveness of EM-based approaches, where they have been shown to outperform BBSE and RLLS on benchmark datasets such as CIFAR10 and MNIST \cite{Alexandari2020, Garg2020}. These methods establish practical mechanisms for estimating and correcting label shift, but their original formulations assume a shared label space and do not explicitly represent an additional OOD component.

Recently, Bayesian-based approaches that incorporate prior information into target prior estimation have attracted increasing attention, as they provide a principled way to regularize the estimation process and improve robustness under large-scale and long-tailed target observations. Ye \textit{et al.} \cite{Ye2024} proposed Maximum A Posteriori Label Shift (MAPLS), together with posterior sampling and Adaptive Prior Learning (APL), to address class imbalance problem. Our previous work \cite{Hu2025} further developed Full Maximum A Posteriori Label Shift (FMAPLS), which jointly updates the class priors and Dirichlet hyperparameters within the EM iterations, thereby enabling more accurate target porirs estimation. These studies motivate adaptive prior modeling, although their closed-set formulations do not directly address the allocation of probability mass between known ID classes and an aggregate OOD category.

Online label shift considers sequential observations with time varying class priors. Wu \textit{et al.} \cite{Wu2021} developed adaptation algorithms based on Follow the History (FTH) and Online Gradient Descent (OGD) methods using unlabeled target data. Bai \textit{et al.} \cite{Bai2022} introduced an unbiased risk estimator and online ensemble algorithms with dynamic regret guarantees, while Baby \textit{et al.} \cite{Baby2023} reduced adaptation to online regression and achieved optimal dynamic regret without prior knowledge of the extent of distribution shift. Dai \textit{et al.} \cite{Dai2025} further developed a convex risk estimator with minimax-optimal universal dynamic regret. From a Bayesian perspective, Our previous work \cite{Hu2025b} proposed online-FMAPLS, combining stochastic approximation EM with adaptive Dirichlet hyperparameters and surrogate updates. These methods address temporal adaptation to changing label distributions, whereas the present work focuses on joint ID prior and OOD proportion estimation for a given target dataset, with hyperparameters adapted across inference iterations.

Open-set label shift extends prior estimation to settings where novel classes appear at deployment. Garg \textit{et al.} \cite{Garg2022} formalized this problem, established identifiability conditions, and developed methods for target prior estimation and classification. Ye \textit{et al.} \cite{Ye2025} introduced a reference OOD-based framework that combines an ID classifier with an ID/OOD classifier to estimate ID class priors and ID/OOD proportions through EM without classifier retraining. From a semiparametric perspective, Liu \textit{et al.} \cite{Liu2025} proposed a density ratio framework that allows overlap between known and novel classes while ensuring identifiability under its modeling assumptions, and developed empirical likelihood estimators, confidence intervals, and an EM algorithm. In the online setting, Qian \textit{et al.} \cite{Qian2025} addressed changing label distributions with emerging new classes by combining risk rewriting and mixture-proportion estimation with online ensemble learning. These works establish open-set label shift estimation as an important extension of classical label shift correction toward more realistic open-world and streaming scenarios.

\subsection{Main Contributions} \label{Section 1-3}
The main contributions of this paper are summarized as follows:
% \textbf{Adaptive Bayesian framework for reference open-set label shift estimation:} We propose R-OOD-FMAPLS, which jointly estimates the test time ID class priors and OOD proportion using an adaptive $K+1$-dimensional Dirichlet distribution and a MAP-EM procedure. We further establish the concavity of the update objectives and develop an efficient closed form LSF-based update scheme based on the asymptotic behavior of the hyperparameter objective.

% \textbf{Theoretical analysis under OOD mismatch:} We investigate the impact of distributional discrepancies between reference and test time OOD samples. By establishing the Lipschitz continuity of the observed-data score function, we derive Wasserstein-distance-based upper bounds on the estimation perturbations of the target class priors and ID proportion, providing a theoretical characterization of sensitivity to OOD mismatch.

\textbf{Adaptive Bayesian framework for reference open-set label shift estimation:} We propose R-OOD-FMAPLS, a Bayesian framework that jointly estimates the test time ID class priors and OOD proportion by integrating the outputs of an ID classifier and an ID/OOD classifier. We employ a $(K+1)$-dimensional Dirichlet distribution to regularize target prior and develop an adaptive MAP-EM procedure that iteratively updates both the target class prior and their associated hyperparameters, allowing the prior distribution to adjust its mean and concentration without retraining either classifier.

\textbf{Efficient Dirichlet hyperparameter adaptation:} We investigate the concavity of MAP-EM update objectives and further characterize the unboundedness of the Dirichlet hyperparameter objective, identifying its asymptotic maximizing direction. Based on these properties, we develop a LSF-based update scheme that provides efficient closed-form hyperparameter updates through a concentration constraint, thereby regularizing the otherwise unbounded optimization problem.

\textbf{Theoretical sensitivity analysis under reference-test OOD mismatch:} We investigate the impact of discrepancies between reference and test time OOD distributions on the proposed estimation framework. By establishing the Lipschitz continuity of the observed data score function and exploiting the proportional structure of the adaptive Dirichlet update, we derive Wasserstein distance-based upper bounds for the target class prior and ID proportion, providing a theoretical characterization of sensitivity to OOD mismatch.

\subsection{Organization} \label{Section 1-4}
The remainder of this paper is organized as follows. Section~\ref{Section 2} introduces the problem formulation of reference open-set label shift and the dual classifier observation model. Section~\ref{Section 3} presents the proposed R-OOD-FMAPLS framework, including MAP-EM-based estimation, concavity analysis, and efficient Dirichlet hyperparameter adaptation via the LSF update scheme. Section~\ref{Section 4} provides a theoretical sensitivity analysis under reference-test OOD distribution mismatch and derives Wasserstein distance-based estimation error bounds. Section~\ref{Section 5} presents experimental results on ID prior and ID proportion estimation under various label shift and OOD settings, together with ablation studies. Finally, Section~\ref{Section 6} concludes the paper.

\section{Preliminaries and Problem Statement} \label{Section 2}
Consider $\bm{X}$ denote the input space, and $\bm{Y}=\bm{Y}_{\text{ID}}\cup\{K+1\}=\{1,2,\ldots,K,K+1\}$ denote the label space, where the first $K$ labels correspond to ID classes and the label $K+1$ represents the OOD class. To characterize the ID/OOD composition in the training domain, we introduce a binary variable $B_s$, which follows Bernoulli distribution: $B_s \sim \mathrm{Bern}(\rho_s)$, where $P(b_s=1)=\rho_s$. The prior probability of test domain is denoted as $\bm{\pi}=[\pi_1,\pi_2,...,\pi_{K+1}]\in\Delta^{K}$. Thus, the formal training prior probabilities and the corresponding marginal probability can be respectively written as:
\begin{align}
    \label{eq1}
    P(Y_s=j|b_s,\bm{\varepsilon})=\left\{
        \begin{aligned}
        &\varepsilon_j, \;\; \text{if}\;\;b_s=1, j\in \bm{Y}_{\text{ID}}\\
        &1, \;\;\;\, \text{if}\;\;b_s=0, j=K+1 \\
        &0, \;\;\;\, \text{otherwise}
    \end{aligned}
    \right.
\end{align}
\vspace{-4pt}
\begin{align}
    \label{eq2}
    P(Y_s=j)=\left\{
        \begin{aligned}
        &\rho_s\varepsilon_j, \;\;\;\;\;\;\;\;\, \text{if}\;\;j=1,...,K\\
        &1-\rho_s, \;\;\;\;\;\, \text{if}\;\;j=K+1 
    \end{aligned}
    \right.
\end{align}
where $\bm{\varepsilon}$ and $\rho_s$ respectively denote the training dataset ID class prior probability and the training ID proportion.

The proposed algorithm constructs a dual-observation statistical model by jointly exploiting the outputs of an ID classifier and an ID/OOD scoring model, which characterize the ID class identity and ID/OOD status of each input sample, respectively. A neural network-based ID classifier is trained to learn a mapping $\bm{f}:\bm{X}\rightarrow\Delta^{K-1}$ that produces a class posterior probability vector $\bm{f}(x_i)=P_s(\bm{Y}\mid x_i, B_s=1)$ for each sample $x_i\in\bm{X}$. The predicted label $\hat{Y}$ is obtained as the class corresponding to the maximum posterior probability. The ID/OOD scoring model $r_s(x_i)\in\mathbb{R}$ assigns a scalar score to each input sample $x_i$, and the score direction is chosen such that a larger value indicates that the sample is more likely to belong to the ID classes. To obtain a probabilistic interpretation of the ID/OOD score, we further apply a sigmoid rescaling approximation to $r_s(x_i)$, transforming it into a posterior probability $h(x_i)=P_s(B_s=1|x_i)$ of the sample being ID. Thus, the marginal posterior probability can be further expressed as:
\begin{align}
    \label{eq3}
    P_s(y_i=j\mid x_i)=\left\{
        \begin{aligned}
        &h(x_i)f_j(x_i),\;\ j \in \{1,2,\ldots,K\} \\
        &1-h(x_i),\;\;\;\;\ j=K+1
    \end{aligned}
    \right.
\end{align}
% \textcolor{red}{The detailed derivative of sigmoid rescaling approximation is shown in Appendix.}
\begin{definition}
\label{Definition 1}
(Reference Open-set Label Shift): Define $\bm{Y}_s=\bm{Y}_t=\bm{Y}$. Reference open-set label shift means that the label prior probability between source label space $\bm{Y}_s$ and test label space $\bm{Y}_t$ may change, while the class conditional distribution $P(X|Y)$ remains invariant, i.e.:
\begin{align}
    \label{eq4}
    \left\{
        \begin{aligned}
        &P(Y_s)\neq P(Y_t) \\
        &P(X_s|Y_s)=P(X_t|Y_t),\quad \forall y \in \{1,2,\ldots,K+1\}
    \end{aligned}
    \right.
\end{align}
\end{definition}

To generate reference OOD samples for the training set, we combine the original training data with Gaussian noise $\gamma\cdot\mathcal{N}(0,1)$, where $\gamma$ denotes the noise intensity \cite{Ye2025}. A larger $\gamma$ increases the separability between ID and reference OOD samples, potentially improving the reliability of the ID/OOD classifier outputs.

To flexibly and accurately characterize the ID class priors and the proportion of test time ID data, we jointly model them using a $(K+1)$-dimensional Dirichlet distribution. Since the Dirichlet distribution is a multivariate generalization of the Beta distribution defined over a high-dimensional simplex \cite{Lin2016}, the probability density function (PDF) can thus be expressed as:
\begin{align}
    \label{eq5}
    \text{Dir}(\bm{\varrho}; \bm{\alpha})=\frac{\Gamma(\sum_{k=1}^{K+1}\alpha_{k})}{\prod_{k=1}^{K+1} \Gamma(\alpha_{k})}\prod_{k=1}^{K+1}\varrho_{k}^{\alpha_{k}-1} \quad \; \sum_{k=1}^{K+1}\varrho_k=1
\end{align}
where $\Gamma(\cdot)$ is the Gamma function. It is worth noting that this distribution is parameterized by a $(K+1)$-dimensional hyperparameter vector $\bm{\alpha} \in \mathbb{R}_{>0}^{K+1}$, which controls its shape, and the distribution will reduce to a uniform distribution over the probability simplex when $\bm{\alpha}=\bm{1}_{K+1}$.

\vspace{-5pt}
\section{Reference Open-set Label Shift Estimation with Dynamic Adaptation} \label{Section 3}
\begin{figure}[!t]
    \centering
    \includegraphics[width=2.8in]{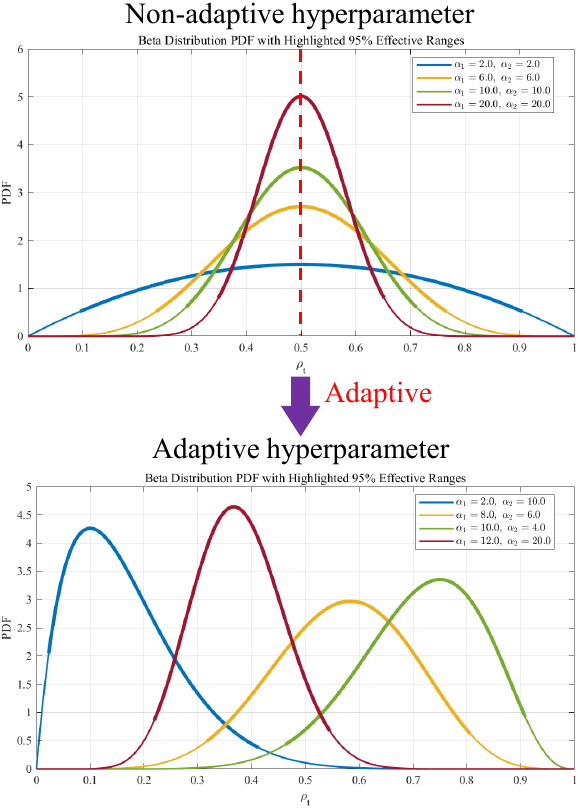}
    \vspace{-6pt}
    \caption{Up: Beta distribution PDFs with identical $\bm{\alpha}$ components. Down: Beta distribution PDFs with adaptive $\bm{\alpha}$. Under non-adaptive hyperparameters \cite{Ye2025}, the effective ranges of the distribution are primarily concentrated around $\rho_t=0.5$. In contrast, the adaptive mechanism adjusts and concentrates the effective ranges over specific subregions of $[0,1]$ according to the observations, thereby improving the expressiveness for modeling complex probability distributions. The same mechanism extends naturally to the Dirichlet distribution.}
    \label{Figure2}
    \vspace{-10pt}
\end{figure}

This section presents the MAP-EM-based framework for reference open-set label shift estimation, referred to as R-OOD-FMAPLS. In contrast to closed-set label shift estimation and the existing non-adaptive Bayesian open-set approach, which assumes identical hyperparameter components for the Dirichlet and Beta distributions at each iteration \cite{Ye2025}, our method estimates the test time prior $\bm{\pi}$ from unlabeled target samples with optimization-motivated adaptive $\bm{\alpha}$ regularization, given pretrained ID and ID/OOD classifiers. Fig.~\ref{Figure2} illustrates the effectiveness of adaptive hyperparameter updating in the Beta distribution setting.
\subsection{R-OOD-FMAPLS algorithm} \label{Section 3-1}
Assume $\bm{X}_t=\{x_i\}_{i=1}^N$ denote the unlabeled test samples and $\bm{Y}_t=\{y_i\}_{i=1}^N$ denote the corresponding latent labels. According to the reference open-set label shift definition introduced in Section~\ref{Section 2}, the complete-data posterior distribution of $\bm{\pi}$ with $\bm{\alpha}$ regularization can be factorized written as:
\begin{align}
    \label{eq6}
    &P(\boldsymbol{\pi}|\boldsymbol{X}_t, \boldsymbol{Y}_t;\boldsymbol{\alpha}) \\
    &=\frac{P(\boldsymbol{X}_t, \boldsymbol{Y}_t|\boldsymbol{\pi};\boldsymbol{\alpha})P(\boldsymbol{\pi};\boldsymbol{\alpha})}{P(\boldsymbol{X}_t, \boldsymbol{Y}_t;\boldsymbol{\alpha})}=\frac{1}{Z}\mathrm{Dir}(\bm{\pi}; \bm{\alpha})\prod_{i=1}^{N}P_t(x_i,y_i|\bm{\pi};\boldsymbol{\alpha}) \nonumber \\
    &=\frac{1}{Z}\mathrm{Dir}(\bm{\pi}; \bm{\alpha})\prod_{i=1}^{N}\Bigg\{\prod_{j=1}^{K}\big[P_t(x_i,y_i=j|\bm{\pi};\boldsymbol{\alpha})\big]^{\delta(y_i=j)} \nonumber \\
    &\times P_t(x_i,y_i=K+1|\bm{\pi};\boldsymbol{\alpha})^{\delta(y_i=K+1)}\Bigg\} \nonumber \\
    &=\frac{1}{Z}\mathrm{Dir}(\bm{\pi}; \bm{\alpha})\prod_{i=1}^{N}\Bigg\{\prod_{j=1}^{K}\underbrace{\big[P_s(x_i|y_i=j)\pi_j\big]^{\delta(y_i=j)}}_{\text{ID data contribution}} \nonumber \\
    &\times\underbrace{\big[P_s(x_i|y_i=K+1)\pi_{K+1}\big]^{\delta(y_i=K+1)}}_{\text{OOD data contribution}}\Bigg\} \nonumber
\end{align}
where $\delta(\cdot)$ is the Kronecker delta function. The above formulation follows from decomposing the test-domain likelihood into an ID component, weighted by $\pi_j$, and an OOD component, weighted by $\pi_{K+1}$, while preserving the class-conditional invariance assumption. Based on this complete-data posterior, we next derive a MAP-EM procedure that iteratively infers test time prior $\bm{\pi}$ while adaptively updating their corresponding Dirichlet hyperparameters $\bm{\alpha}$.

In the \textbf{E-step} of our proposed algorithm, the expectation of complete-data logarithm posterior function conditioned on $\bm{\pi}^{(t)}$ at $t$-th iteration can be expressed as:
\begin{align}
   \label{eq7}
   \mathbb{E}&_{\bm{Y}|\bm{X},\bm{\pi}^{(t)}}\log P(\boldsymbol{\pi}|\boldsymbol{X}_t, \boldsymbol{Y}_t;\boldsymbol{\alpha}) \\
   &=C+\underbrace{\log\frac{\Gamma(\sum_{j=1}^{K+1}\alpha_{j})}{\prod_{j=1}^{K+1} \Gamma(\alpha_{j})}+\sum_{j=1}^{K+1}(\alpha_j-1)\log\pi_j}_{\text{Dirichlet prior contribution}} \nonumber \\
   &+\sum_{i=1}^{N}\sum_{j=1}^{K}\underbrace{P_t(y_i=j|x_i;\bm{\pi}^{(t)})\log\pi_j}_{\text{ID data contribution}} \nonumber \\
   &+\sum_{i=1}^{N}\underbrace{P_t(y_i=K+1|x_i;\bm{\pi}^{(t)})\log\pi_{K+1}}_{\text{OOD data contribution}} \nonumber
\end{align}
\vspace{-12pt}
\begin{align}
    \label{eq8}
    &P_t(y_i=j|x_i;\bm{\pi}^{(t)}) \\
    &=\frac{\frac{\pi_j^{(t)}}{\rho_s\varepsilon_j}h(x_i)f_j(x_i)}{\sum\limits_{j=1}^K\frac{\pi_j^{(t)}}{\rho_s\varepsilon_j}h(x_i)f_j(x_i)+\frac{\pi_{K+1}^{(t)}}{1-\rho_s}(1-h(x_i))}=\pi_j^{(t)}B_{i,j}^{(t)} \nonumber
\end{align}
\vspace{-12pt}
\begin{align}
    \label{eq9}
    &P_t(y_i=K+1|x_i;\bm{\pi}^{(t)}) \\
    &=\frac{\frac{\pi_{K+1}^{(t)}}{1-\rho_s}(1-h(x_i))}{\sum\limits_{j=1}^K\frac{\pi_j^{(t)}}{\rho_s\varepsilon_j}h(x_i)f_j(x_i)+\frac{\pi_{K+1}^{(t)}}{1-\rho_s}(1-h(x_i))}=\pi_{K+1}^{(t)}B_{i,K+1}^{(t)} \nonumber
\end{align}
where $C$ contains all terms independent of $\bm{\pi}$, $P_t(y_i=j\mid x_i;\bm{\pi}^{(t)})$ and $P_t(y_i=K+1\mid x_i;\bm{\pi}^{(t)})$ denote the posterior responsibilities of test sample $x_i$ for the ID class $j$ and the OOD class $K+1$, respectively. These responsibilities act as soft assignments in the MAP-EM procedure and determine how each unlabeled test sample contributes to the subsequent updates of the test time ID prior and the ID proportion. The detailed derivative of Eq.~(\ref{eq7})-(\ref{eq9}) are given in Appendix \ref{Appendix-1}.

For the update of $\bm{\pi}$ in the \textbf{M-step} of our method, the goal is to maximize terms related to $\bm{\pi}$ in the expectation function with normalization constraints:
\begin{align}
    \label{eq10}
    \left\{
        \begin{aligned}
        &\mathop{\arg\max}_{\boldsymbol{\pi}}\;L_{\pi}(\bm{\pi})
        =\mathop{\arg\max}_{\boldsymbol{\pi}}
        \Bigg[
        \sum_{j=1}^{K+1}(\alpha_j^{(t)}-1)\log\pi_j \\
        &\qquad\qquad\qquad
        +\sum_{i=1}^{N}\sum_{j=1}^{K+1}
        \pi_j^{(t)}B_{i,j}^{(t)}\log\pi_j
        \Bigg] \\
        &\text{s.t.}: \;\; \sum_{j=1}^{K+1}\pi_j=1
        \;\; \text{and} \;\; \pi_j>0
        \end{aligned}
    \right.
\end{align}
Using the Lagrange Multiplier Method, the Lagrangian function $L_{\pi}(\bm{\pi},\lambda)$ can be formulated as:
\begin{align}
    \label{eq11}
    L_{\pi}(\bm{\pi},\lambda)&=\sum_{j=1}^{K+1}(\alpha_j^{(t)}-1)\log\pi_j \\
    &+\sum_{i=1}^{N}\sum_{j=1}^{K+1}\pi_j^{(t)}B_{i,j}^{(t)}\log\pi_j+\lambda\Big(1-\sum_{j=1}^{K+1}\pi_j\Big)  \nonumber
\end{align}
By setting the partial derivatives of $L_{\pi}(\bm{\pi},\lambda)$ with respect to $\bm{\pi}$ and $\lambda$ equal to zero and solving the resulting equations, the iterative update formula for $\bm{\pi}$, for $j\in\{1,...,K+1\}$, can be obtained as follow:
\begin{align}
    \label{eq12}
    \pi_j^{(t+1)}=\frac{\alpha_j^{(t)}-1+\sum_{i=1}^{N}\pi_j^{(t)}B_{i,j}^{(t)}}{\sum_{l=1}^{K+1}\left[\alpha_l^{(t)}-1+\sum_{i=1}^{N}\pi_l^{(t)}B_{i,l}^{(t)}\right]}
\end{align}

For the optimization-motivated update of $\bm{\alpha}$, the goal is to maximize terms related to $\bm{\alpha}$ in the expectation function:
\begin{align}
    \label{eq13}
    \mathop{\arg\max}_{\bm{\alpha}}\;L_{\bm{\alpha}}(\bm{\alpha})&=\mathop{\arg\max}_{\bm{\alpha}}\;\log\frac{\Gamma(\sum_{k=1}^{K+1}\alpha_k)}{\prod_{k=1}^{K+1}\Gamma(\alpha_k)} \\
    &+\sum_{j=1}^{K+1}(\alpha_j-1)\log\pi_j^{(t+1)} \nonumber
\end{align}
Due to the existence of Gamma function $\Gamma(\cdot)$ in $L_{\bm{\alpha}}(\bm{\alpha})$, it is difficult to derive a closed-form update for $\bm{\alpha}$. To iteratively optimize the Dirichlet hyperparameters, we employ first-order gradient ascent method for $j\in\{1,...,K+1\}$, which is given by:
\begin{align}
    \label{eq14}
    \alpha_j^{(t+1)}=\alpha_j^{(t)}+\mu\left[-\psi(\alpha_j^{(t)})+\psi(\sum_{n=1}^{K+1}\alpha_n^{(t)})+\log\pi_j^{(t+1)}\right]
\end{align}
where $\psi(\cdot)$ is digamma function, $\mu$ is learning rate. It is worth noting that $\alpha_j\geq1$ is also imposed to ensure the non-negativity of $\bm{\pi}$ during the update process.

\subsection{Concavity analysis of log-update equations} \label{Section 3-2}
To ensure the update of $\bm{\pi}$ and $\bm{\alpha}$ converge to the maximum point during each iteration, it is necessary to prove parameter log-update equations $L_{\pi}(\bm{\pi})$ and $L_{\bm{\alpha}}(\bm{\alpha})$ all concave.

\begin{lemma}
\label{Lamma 1}
(Concavity of the MAP-EM log-update equations): Fix the quantities computed at iteration $t$, the log-update equations of $\bm\pi$ and $\bm\alpha$ are all concave within their respective domains.
\end{lemma}

\begin{proof}
As for equation $L_{\pi}(\bm\pi)$ with normalization constraints, we can rewrite it as:
\begin{align}
    \label{eq15}
    &L_{\pi}(\bm{\pi})=\sum_{j=1}^{K}(\alpha_j^{(t)}-1)\log\pi_j \\
    &+(\alpha_{K+1}^{(t)}-1)\log\left(1-\sum_{j=1}^{K}\pi_j\right)+\sum_{i=1}^{N}\sum_{j=1}^{K}\pi_j^{(t)}B_{i,j}^{(t)}\log\pi_j \nonumber \\
    &+\sum_{i=1}^{N}\pi_{K
    +1}^{(t)}B_{i,K+1}^{(t)}\log\left(1-\sum_{j=1}^{K}\pi_j\right) \nonumber
\end{align}
To establish the concavity of Eq.~(\ref{eq15}), it is sufficient to prove that its Hessian matrix is negative semi-definite. Based on this, the Hessian matrix of $L_{\pi}(\bm{\pi})$ can be written as:
\begin{align}
    \label{eq16}
    \nabla^2L_{\pi}(\bm{\pi})&=-\mathrm{diag}\left[\frac{\alpha_k^{(t)}-1+\sum_{i=1}^{N}\pi_k^{(t)}B_{i,k}^{(t)}}{\pi_k^2}\right] \\
    &-\frac{\alpha_{K
    +1}^{(t)}-1+\sum_{i=1}^{N}\pi_{K
    +1}^{(t)}B_{i,K+1}^{(t)}}{\left(1-\sum_{j=1}^{K}\pi_j\right)^2}\bm{1}_K\bm{1}_K^{\top} \nonumber
\end{align}
where $\mathrm{diag}[\cdot]$ and $\bm{1}_K\bm{1}_K^\top$ are respectively $K$-dimensional diagonal matrix and all-$\bm1$ matrix. Now take any $K$-dimensional non-zero real column vector $\bm{z}\in\mathbb{R}^{K}$, we can derive the following equation:
\begin{align}
    \label{eq17}
    &\bm{z}^{\top}\nabla^2L_{\pi}(\bm{\pi})\bm{z}=-\sum_{k=1}^{K}\left(\alpha_k^{(t)}-1+\sum_{i=1}^{N}\pi_k^{(t)}B_{i,k}^{(t)}\right)\frac{z_k^2}{\pi_k^2}\\
    &-\left(\alpha_{K
    +1}^{(t)}-1+\sum_{i=1}^{N}\pi_{K
    +1}^{(t)}B_{i,K+1}^{(t)}\right)\frac{\left(\sum_{j=1}^{K}z_j\right)^2}{\left(1-\sum_{j=1}^{K}\pi_j\right)^2} \nonumber
\end{align}
Due to $\alpha_k^{(t)}-1+\sum_{i=1}^{N}\pi_k^{(t)}B_{i,k}^{(t)}\geq0$, and $\alpha_{K
+1}^{(t)}-1+\sum_{i=1}^{N}\pi_{K+1}^{(t)}B_{i,K+1}^{(t)}\geq0$, the Hessian matrix of $L_{\pi}(\bm{\pi})$ is a negative semi-definite matrix, therefore $\bm{\pi}$ log-update equation is a concave function.

As for equation $L_{\bm{\alpha}}(\bm{\alpha})$, due to the second term $\sum_{j=1}^{K+1}(\alpha_j-1)\log\pi_j$ is a linear combination of $\bm{\alpha}$, therefore we only need to prove $\log\frac{\Gamma(\sum_{k=1}^{K+1}\alpha_k)}{\prod_{k=1}^{K+1}\Gamma(\alpha_k)}$ is a concave function. As discussed in \cite{Huang2005, Nielsen2010}, Dirichlet distribution belongs to the \textit{exponential family}, which implies that $\log\frac{\prod_{k=1}^{K+1}\Gamma(\alpha_k)}{\Gamma(\sum_{k=1}^{K+1}\alpha_k)}$ is convex. Consequently, $\bm{\alpha}$ log-update equation is a concave function.
\end{proof}

\subsection{Linear surrogate function-based $\bm{\alpha}$ update} \label{Section 3-3}
\begin{lemma}
\label{Lamma 2}
(Unboundedness and asymptotic maximizing ray of 
$L_{\boldsymbol{\alpha}}$): The Dirichlet hyperparameter update function $L_{\boldsymbol{\alpha}}$ defined in $\bm{\alpha}\in\mathbb{R}_{>0}^{K+1}$ has
no finite maximizer, and the asymptotic maximizing ray is 
$\mathcal{R}=\left\{\bm{\alpha}=c\bm{\pi}^{(t+1)}:c>0\right\}$.
\end{lemma}
\begin{proof}
Take an arbitrary fixed probability vector $\bm{q}=[q_1,q_2,...,q_{K},q_{K+1}]$, $q_j>0$ and set the Dirichlet hyperparameter $\bm{\alpha}=c\bm{q}$, $c>0$, $c\rightarrow+\infty$. Thus, $L_{\boldsymbol{\alpha}}$ can be further rewritten as:
\begin{align}
    \label{eq18}
    &L_{\bm{\alpha}}(c\bm{q})=\log\left(\Gamma\left(\sum_{k=1}^{K+1}cq_k\right)\right) \\
    &-\sum_{k=1}^{K+1}\log\Gamma(cq_k)+\sum_{k=1}^{K+1}(cq_k-1)\log\pi_k^{(t+1)} \nonumber \\
    &=\log\left(\Gamma\left(c\right)\right)-\sum_{k=1}^{K+1}\log\Gamma(cq_k)+\sum_{k=1}^{K+1}(cq_k-1)\log\pi_k^{(t+1)} \nonumber
\end{align}

According to the Stirling expansion of $\log\Gamma(x)$ as $x\to+\infty$ \cite{Olver2010}, Eq. (\ref{eq18}) can be approximated as follow:
\begin{align}
    \label{eq19}
    \log\Gamma(x)=(x-\frac{1}{2})\log x-x+\frac{1}{2}\log(2\pi)+\mathcal{O}(x^{-1})
\end{align}
\begin{align}
    \label{eq20}
    &L_{\bm{\alpha}}(c\bm{q})=(c-\frac{1}{2})\log c-c-\frac{K}{2}\log(2\pi) \\
    &-\sum_{k=1}^{K+1}\left[(cq_k-\frac{1}{2})\log (cq_k)-cq_k\right]+\sum_{k=1}^{K+1}(cq_k-1)\log\pi_k^{(t+1)} \nonumber \\
    &=(c-\frac{1}{2})\log c+\frac{1}{2}\sum_{k=1}^{K+1}\log (cq_k)
    -\sum_{k=1}^{K+1}log\pi_k^{(t+1)} \nonumber \\
    &-\frac{K}{2}\log(2\pi)-c\sum_{k=1}^{K+1}\left[q_k\log cq_k-q_k\log\pi_k^{(t+1)}\right] \nonumber \\
    &=\underbrace{\frac{K}{2}(\log \frac{c}{2\pi})}_{\text{logarithm term}}-\underbrace{c\cdot D_{\text{KL}}(\bm{q}||\bm{\pi}^{(t+1)})}_{\text{KL term}} \nonumber \\
    &+\frac{1}{2}\sum_{j=1}^{K+1}\log q_k-\sum_{k=1}^{K+1}\log\pi_{k}^{(t+1)}+\mathcal{O}(c^{-1}) \nonumber
\end{align}
where $D_{\text{KL}}(\bm{q}||\bm{\pi}^{(t+1)})$ is the Kullback-Leibler (KL) divergence between probability vectors $\bm{q}$ and $\bm{\pi}^{(t+1)}$. Eq.~(\ref{eq20}) represents the asymptotic expansion of $L_{\bm{\alpha}}$ along an arbitrary fixed ray. According to the non-negativity of the KL divergence term, with equality holding if and only if $\bm{q}=\bm{\pi}^{(t+1)}$, we consider the following two cases of $L_{\bm{\alpha}}$:

\textbf{Case 1}: When $\bm{q}\neq\bm{\pi}^{(t+1)}$, the KL term asymptotically dominates the logarithm term in Eq.~(\ref{eq20}), because $\log c$ grows sublinearly, whereas the negative KL term decreases at rate $\mathcal{O}(c)$ as $c\to\infty$. Therefore, as $c$ continuously increases, $L_{\bm{\alpha}}$ approaches negative infinity:
\begin{align}
    \label{eq21}
    L_{\bm{\alpha}}\to-\infty, \;\;\; \text{if}\;\;\bm{q}\neq\bm{\pi}^{(t+1)}
\end{align}

\textbf{Case 2}: When $\bm{q}=\bm{\pi}^{(t+1)}$, the KL term equals to 0 and thus the logarithm term dominates Eq.~(\ref{eq20}). Therefore, $L_{\bm{\alpha}}$ approaches positive infinity as $c$ continuously increase:
\begin{align}
    \label{eq22}
    L_{\bm{\alpha}}\to+\infty, \;\;\; \text{if}\;\;\bm{q}=\bm{\pi}^{(t+1)}
\end{align}

Combining the concavity analysis in \textbf{Lamma~\ref{Lamma 1}} and Eqs.~(\ref{eq21})~(\ref{eq22}), the $\bm{\alpha}$ update function defined on $\bm{\alpha}\in\mathbb{R}_{>0}^{K+1}$ does not have a finite maximum; however, $\mathcal{R}=\left\{\bm{\alpha}=c\bm{\pi}^{(t+1)}:c>0\right\}$ is the unique ray along which the function asymptotically approaches its maximum value.
\end{proof}

\begin{figure}[!t]
    \vspace{-10pt}
    \centering
    \subfloat[] {
        \includegraphics[width=1.9in]{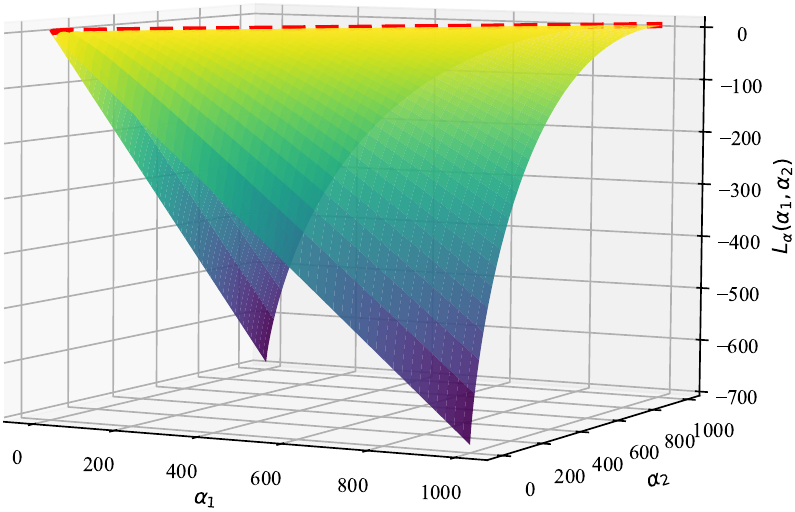}
        \label{Figure3-1}
    }
    \subfloat[] {
        \includegraphics[width=1.5in]{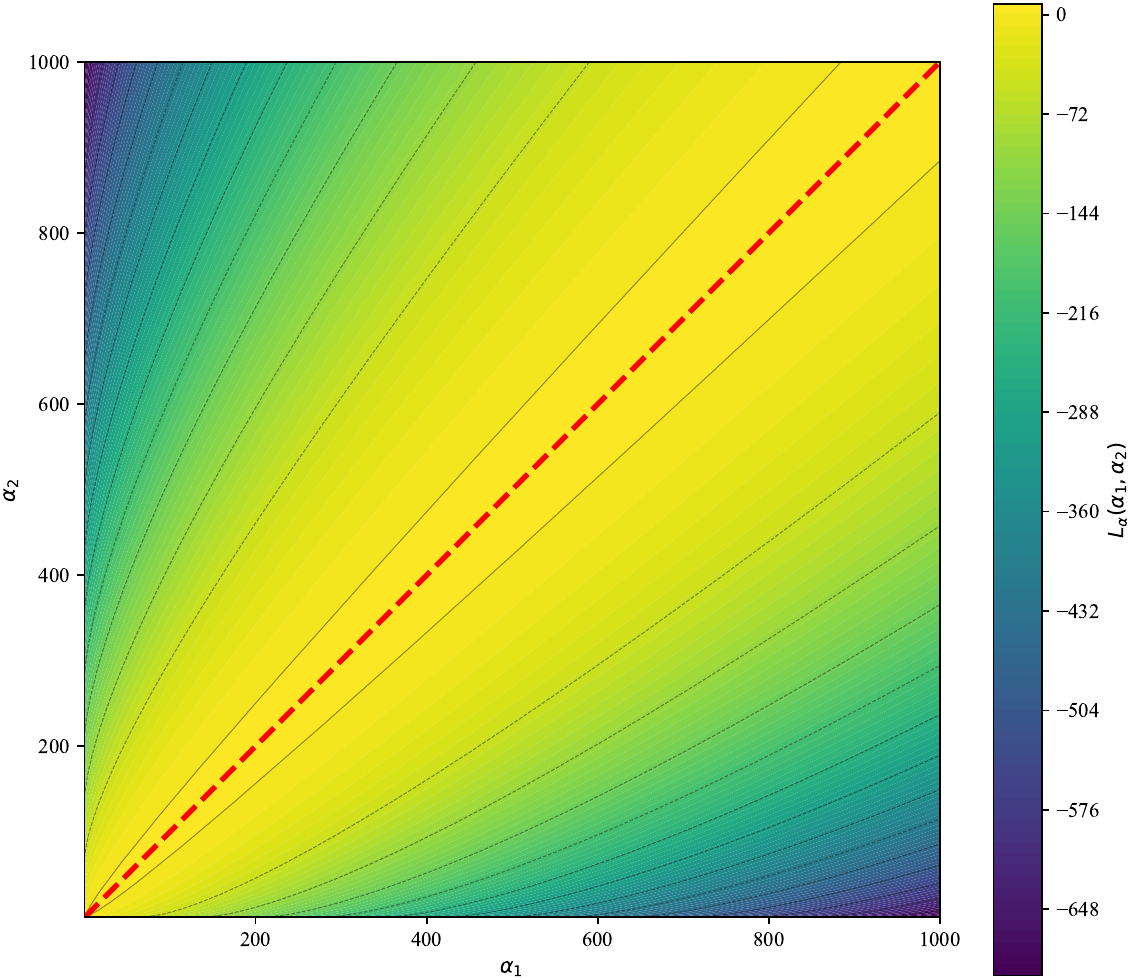}
        \label{Figure3-2}
    }
    \vspace{-6pt}
    \caption{Curve of $L_{\bm{\alpha}}(\alpha_1,\alpha_2)$ with the case $\bm{\pi}^{(t+1)}=[0.5,0.5]$. (a)~Side-view of the curve, (b)~Top-view of the curve.}
    \label{Figure3}
    \vspace{-12pt}
\end{figure}

To intuitively illustrate the concavity and the asymptotic maximizing ray of $L_{\bm{\alpha}}$, Fig.~\ref{Figure3} plot the side-view and top-view curves of $L_{\bm{\alpha}}(\alpha_1,\alpha_2)$ under the case $\bm{\pi}^{(t+1)}=[0.5,0.5]$.

\begin{proposition}
\label{Proposition 1}
(Closed-form LSF update under a maximum-component constraint): We restrict the $L_{\bm{\alpha}}$ maximum search to its asymptotic maximizing ray and impose the component-wise constraint: $\max \bm{\alpha}^{(t+1)}=c_1$. Thus, the final closed-form LSF update equation can be written as:
\begin{align}
    \label{eq23}
    \alpha_{j}^{(t+1)} = \frac{c_1}{\max(\bm{\pi}^{(t+1)})}\pi_{j}^{(t+1)}=\hat{c_1}\pi_{j}^{(t+1)}
\end{align}
\end{proposition}
\begin{proof}
From the preceding \textbf{Lemma~\ref{Lamma 2}}, the only fixed direction along which the objective avoids the negative KL term and tends to $+\infty$ is $\bm{q}=\bm{\pi}^{(t+1)}$. Therefore, LSF restricts the hyperparameter update to the asymptotic maximizing ray: $\bm{\alpha}^{(t+1)}=c\bm{\pi}^{(t+1)}$, $c>0$.

Because the unconstrained $\bm{\alpha}$-update objective function increases without bound as $\bm{\alpha}$ grows along the direction $\bm{\pi}^{(t+1)}$, LSF selects the largest component on this ray and set it to $c_1$:
\begin{align}
    \label{eq24}
    \max \bm{\alpha}^{(t+1)}=c\max\bm{\pi}^{(t+1)}=c_1 \;\;\;\;\; c=\frac{c_1}{\max\bm{\pi}^{(t+1)}}
\end{align}
Substituting Eq.~(\ref{eq24}) into the asymptotic maximizing ray leads to the LSF update function Eq.~(\ref{eq23}).
\end{proof}

The above result clarifies that LSF does not recover a finite maximizer of the original unconstrained objective. Instead, it regularizes the ill-posed hyperparameter update by truncating the unbounded asymptotic maximizing ray at a prescribed component-wise upper bound. The resulting update preserves the direction of the estimated test prior while assigning it a finite concentration.

Based on the LSF update scheme and according to the properties of the Dirichlet distribution, the mean value of the Dirichlet prior in the $j$-th dimension is:
\begin{align}
    \label{eq25}
    \mathbb{E}[\pi_j]=\frac{\alpha_j}{\sum_{k=1}^{K+1}\alpha_k}=\frac{\hat{c_1}\pi_j^{(t+1)}}{\hat{c_1}}=\pi_j^{(t+1)}
\end{align}
Therefore, LSF update scheme can be further interpreted as setting the mean of the Dirichlet prior to the estimate result obtained at iteration $t+1$, while controlling $\hat{c}_1$ to impose prior regularization on subsequent estimation. As illustrated in the upper image of Fig.~\ref{Figure2}, a larger $\hat{c}_1$ results in stronger regularization, whereas a smaller $\hat{c}_1$ allows for greater uncertainty. Finally, test ID prior probability $\pi_j^{\text{ID}}$ for $j\in\{1,...,K\}$ and the ID proportion $\rho_t$ can be written as:
\begin{align}
    \label{eq26}
    \pi^{\text{ID}}_j=\frac{\pi_j}{1-\pi_{K+1}} \;\;\;\; \rho_t=\sum_{j=1}^K\pi_j
\end{align}

Overall, our approach outlined in Algorithm~\ref{alg1} proceeds as follows: Since the true test time prior probability are generally unknown, we initialize all distributions and probabilities using uniform distributions. We then employ a MAP-EM framework to iteratively and jointly update the probabilities and their corresponding hyperparameters. Finally, the estimated probabilities are used to reweight the classifiers' outputs, thereby enhancing classification performance and robustness in shifted and OOD environments.

\begin{algorithm}[!t]
    \caption{Reference-Out of Distribution-Full Maximum A Posterior Label Shift (R-OOD-FMAPLS)}
    \label{alg1}
    \renewcommand{\algorithmicrequire}{\textbf{Input:}}
    \renewcommand{\algorithmicensure}{\textbf{Output:}}
    
    \begin{algorithmic}[1]
        \REQUIRE Test dataset $\bm{X}_t$, training ID prior $\bm{\varepsilon}$, training reference ID proportion $\rho_s$, ID classifier $\bm{f}(x)$ and ID/OOD classifier $h(x)$
        \ENSURE Test domain ID prior probability $P(\bm{Y}_t|B_t=1)=\bm{\pi}^{\text{ID}}$, ID proportion $\rho_t$ and reweighted posterior

        \STATE \textbf{Initialization Step}: Initialize Dirichlet parameter $\bm{\alpha}^{(0)}$, test prior probability $\bm{\pi}^{(0)}$ as uniform distribution:
        \begin{align}
            \bm{\alpha}^{(0)}=\bm{1}  \;\;\;\;\; \pi_j^{(0)}=1/(K+1) \nonumber
        \end{align}
        \FOR{$t=1$ to $T_{\text{max}}$}
            \STATE \textbf{E Step}: Calculate the expectation of complete-data logarithm posterior function according to Eq.~(\ref{eq7})
            \STATE \textbf{M Step}: Obtain $\bm{\pi}^{(t+1)}$ via Eq.~(\ref{eq12})
            \STATE Update $\bm{\alpha}^{(t+1)}$ via LSF Eq.~(\ref{eq23})
        \ENDFOR
        \RETURN Test prior probability $P(\bm{Y}_t)=\bm{\pi}^{T_{\text{max}}}=\boldsymbol{\pi}^*$
        \STATE Calculate test time ID prior $\bm{\pi}^{\text{ID}}$ and ID proportion $\rho_t$ via Eq.~(\ref{eq26})
        \STATE Reweight classifier output via:
        \begin{equation}
            \left\{
                \begin{aligned}
                & P_t(y_i=j| x_i, \boldsymbol{\theta}^{T_{\text{max}}})=\pi_j^*B_{i,j}^{*} \nonumber\\
                & P_t(y_i=K+1| x_i, \boldsymbol{\theta}^{T_{\text{max}}})=\pi_{K+1}^*B_{i,K+1}^{*} \nonumber
            \end{aligned}
            \right.
        \end{equation}
    \end{algorithmic}
\end{algorithm}

\section{Reference-Test OOD Mismatch Analysis} \label{Section 4}
The proposed R-OOD-FMAPLS framework relies on a Gaussian noise-based reference OOD data to construct the ID/OOD classifier. In practical deployment, however, the OOD samples encountered at test time may exhibit statistical characteristics different from those of the reference OOD samples used during training. Such a reference-test OOD mismatch may perturb the posterior responsibilities in the MAP-EM procedure and consequently bias both the estimated ID class prior and the OOD proportion.

In this section, we characterize the impact of this distributional mismatch by first deriving the observed data score function induced by the R-OOD-FMAPLS responsibilities in Eqs. (\ref{eq8}) and (\ref{eq9}), and then establishing estimation error upper bounds in terms of the Wasserstein distance, thereby explicitly quantifying how discrepancies between the reference and target OOD distributions influence estimate errors.

\subsection{Observed data score function} \label{Section 4-1}
For each input sample $x$ in the target domain, define $\bm{U}=\big(h(x),f_1(x),...,f_K(x)\big)$ as the effective observation available to R-OOD-FMAPLS, and let $\tilde{\bm{\pi}}=(\pi_1,...,\pi_K)$ the $K$ independent coordinates of the test prior.
\begin{lemma}
\label{Lamma 3}
(Observed data score representation): Up to a term independent of $\tilde{\bm{\pi}}$, the parameter dependent components of the single observation log-likelihood function $l(U; \tilde{\bm{\pi}})=\log P_t(x;\tilde{\bm{\pi}})$ can be written as:
\begin{align}
    \label{eq27}
    &l(\bm{U};\tilde{\bm{\pi}}) \\
    &=\log\left(\frac{1-h(x)}{1-\rho_s}+\sum_{j=1}^K\widetilde{\pi_j}\left[\frac{h(x)f_j(x)}{\rho_s\varepsilon_j}-\frac{1-h(x)}{1-\rho_s}\right]\right) \nonumber
\end{align}
The corresponding elements of score vector $\bm{s}(\bm{U},\tilde{\bm{\pi}})$ can be further expressed as:
\begin{align}
    \label{eq28}
    s_j(\bm{U};\tilde{\bm{\pi}})&=\nabla_{\tilde{\pi_j}}l(\bm{U}; \tilde{\bm{\pi}})=\widetilde{B}_j-\widetilde{B}_{K+1}
\end{align}

\begin{proof}
According to the total probability theorem and the class conditional invariant assumption in \textbf{Definition \ref{Definition 1}}, $P_t(x;\bm{\pi})$ can be reformulated as:
\begin{align}
    \label{eq29}
    P_t(x;\tilde{\bm{\pi}})&=\sum_{j=1}^{K}P_t(x|y=j)P_t(y=j) \\
    &+P_t(x|y=K+1)P_t(y=K+1) \nonumber \\
    &=P_s(x)\Bigg[\sum_{j=1}^{K}\frac{P_s(y=j|x)}{P_s(y=j)}\widetilde{\pi_j} \nonumber \\
    &+\frac{P_s(y=K+1|x)}{P_s(y=K+1)}\Big(1-\sum_{l=1}^K\widetilde{\pi_l}\Big)\Bigg] \nonumber
\end{align}
Substituting Eqs. (\ref{eq2}) and (\ref{eq3}) into Eq (\ref{eq29}), remove $P_s(x)$ term which is unrelated to $\tilde{\bm{\pi}}$, and take the logarithm yields Eq (\ref{eq27}).

Differentiating Eq. (\ref{eq27}) with respect to the independent coordinate $\pi_j$ gives:
\begin{align}
    \label{eq30}
    \nabla_{\tilde{\pi_j}}l(U; \tilde{\bm{\pi}})&=\frac{\frac{h(x)f_j(x)}{\rho_s\varepsilon_j}-\frac{1-h(x)}{1-\rho_s}}{\sum\limits_{l=1}^K\widetilde{\pi_l}\frac{h(x)f_l(x)}{\rho_s\varepsilon_l}+(1-\sum\limits_{l=1}^K\widetilde{\pi_l})\frac{1-h(x)}{1-\rho_s}} \\
    &=\widetilde{B}_j-\widetilde{B}_{K+1} \nonumber
\end{align}
where $\widetilde{B}_j$ and $\widetilde{B}_{K+1}$ follow the same definitions as in Eqs. (\ref{eq8}) and (\ref{eq9}), with $\bm{\pi}^{(t)}$ replaced by $\tilde{\bm{\pi}}$.
\end{proof}
\end{lemma}

\subsection{Lipschitz constant of the score function} \label{Section 4-2}
\begin{lemma}
\label{Lamma 4}
(Lipschitz constant of R-OOD-FMAPLS score): Assume source prior $P(\bm{Y}_s)=\bm{q}^s$ satisfies $0<q_{\min}^s\le q_l^s\le q_{\max}^s$ and the test prior satisfies $\pi_l\ge\delta>0$, for all $l\in\{1,\ldots,K+1\}$. Then, for any two observations $\bm{u}$ and $\bm{v}$:
\begin{align}
    \label{eq31}
    \|\bm{s}(\bm{u},\tilde{\bm{\pi}})-\bm{s}(\bm{v},\tilde{\bm{\pi}})\|_2\le L_s\|\bm{u}-\bm{v}\|_2
\end{align}
where the Lipschitz constant $L_s$ is:
\begin{align}
    \label{eq32}
    L_s=\sqrt{K}\left[\frac{(\sqrt{2}+1)q_{\text{max}}^s}{q_{\text{min}}^s\delta}+\frac{\sqrt{2}(q_{\text{max}}^s)^2}{(q_{\text{min}}^s)^2\delta^2}\right]
\end{align}
\end{lemma}
\begin{proof}
We first derive a Lipschitz constant for the numerator of Eq. (\ref{eq30}). Rewrite $\frac{h(x)f_j(x)}{\rho_s\varepsilon_j}$ as $r_j(\bm{U})$, $\frac{1-h(x)}{1-\rho_s}$ as $r_o(\bm{U})$, and $d_j(\bm{U})=r_j(\bm{U})-r_o(\bm{U})$, $j\in\{1,...,K\}$. For any two observations $\bm{u}$, $\bm{v}$ and by the triangle inequality, we obtain:
\begin{align}
    \label{eq33}
    \|\bm{d}(\bm{u})-\bm{d}(\bm{v})\|_2&=\|(\bm{r}(\bm{u})-\bm{r}(\bm{v}))+(\bm{r}_o(\bm{v})-\bm{r}_o(\bm{u}))\|_2 \\
    &\le \|\bm{r}(\bm{u})-\bm{r}(\bm{v})\|_2+\|\bm{r}_o(\bm{u})-\bm{r}_o(\bm{v})\|_2 \nonumber \\
    &\le \sqrt{K}(L+L_o)\|\bm{u}-\bm{v}\|_2 \nonumber
\end{align}
where $\sqrt{K}(L+L_o)$ is a Lipschitz constant for $\bm{d}(\bm{U})$, $L$ and $L_o$ are the Lipschitz constants of $r_j(\bm{U})$ and $r_o(\bm{U})$, respectively, obtained as the supremum of the absolute values of their derivatives \cite{Weng2018}:
\begin{align}
    \label{eq34}
    L=\sup\limits_{\bm{U}} \|\nabla_{\bm{U}} r_j(\bm{U})\|_2\le\frac{\sqrt{1^2+1^2}}{q_j^s}\le\frac{\sqrt{2}}{q_\text{min}^s}
\end{align}
\vspace{-10pt}
\begin{align}
    \label{eq35}
    L_o=\sup\limits_{\bm{U}} \|\nabla_{\bm{U}} r_o(\bm{U})\|_2\le\frac{1}{q_j^s}\le\frac{1}{q_\text{min}^s}
\end{align}
Thus, a Lipschitz constant of numerator $\bm{d}(\bm{U})$ is $\frac{\sqrt{K}(\sqrt{2}+1)}{q_\text{min}^s}$.

We second derive a Lipschitz constant for the denominator of Eq. (\ref{eq30}) $M(\bm{U},\bm{\pi})$. For any two observations $\bm{u}$, $\bm{v}$, we can obtain:
\begin{align}
    \label{eq36}
    &|M(\bm{u},\bm{\pi})-M(\bm{v},\bm{\pi})| \\
    &=\left\|\sum_{j=1}^K\pi_j(r_j(\bm{u})-r_j(\bm{v}))+\pi_{K+1}(r_o(\bm{u})-r_o(\bm{v}))\right\|_2 \nonumber \\
    &\le \sum_{j=1}^K\pi_j\|r_j(\bm{u})-r_j(\bm{v})\|_2+\pi_{K+1}\|r_o(\bm{u})-r_o(\bm{v})\|_2 \nonumber \\
    &\le \Bigg(\sum_{j=1}^K\pi_j\frac{\sqrt{2}}{q_\text{min}^s}+\pi_{K+1}\frac{1}{q_\text{min}^s}\Bigg)\|\bm{u}-\bm{v}\|_2 \le \frac{\sqrt{2}}{q_\text{min}^s}\|\bm{u}-\bm{v}\|_2 \nonumber
\end{align}
Thus, a Lipschitz constant of denominator $M(\bm{U},\bm{\pi})$ is $\frac{\sqrt{2}}{q_\text{min}^s}$.

Next, we respectively derive a upper bound and a lower bound for $\bm{d}(\bm{U})$ and $M(\bm{U},\bm{\pi})$:
\begin{align}
    \label{eq37}
    \|\bm{d}(\bm{U})\|_2&=\|\bm{r}(\bm{U})-\bm{r}_o(\bm{U})\|_2 \\
    &=\sqrt{K}\|r_j(\bm{U})-r_o(\bm{U})\|_2 \le \frac{\sqrt{K}}{q_\text{min}^s} \nonumber
\end{align}
\vspace{-10pt}
\begin{align}
    \label{eq38}
    M(\bm{U},\bm{\pi})&=\sum_{j=1}^K\pi_jr_j(\bm{U})+\pi_{K+1}r_o(\bm{U}) \\
    &\ge \delta\Bigg[\sum_{j=1}^Kr_j(\bm{U})+r_o(\bm{U})\Bigg] \nonumber \\
    &\ge \delta\Bigg[\frac{h(x)}{q_{\text{max}}^s}\sum_{j=1}^Kf_j(x)+\frac{1-h(x)}{q_{\text{max}}^s}\Bigg]=\frac{\delta}{q_{\text{max}}^s} \nonumber
\end{align}

Finally, we derive a Lipschitz constant for the score function $\bm{s}(\bm{U};\tilde{\bm{\pi}})$:
\begin{align}
    \label{eq39}
    &\|\bm{s}(\bm{u};\tilde{\bm{\pi}})-\bm{s}(\bm{v};\tilde{\bm{\pi}})\|_2=\left\|\frac{\bm{d}(\bm{u})}{M(\bm{u},\bm{\pi})}-\frac{\bm{d}(\bm{v})}{M(\bm{v},\bm{\pi})}\right\|_2 \\
    &=\left\|\frac{\bm{d}(\bm{u})-\bm{d}(\bm{v})}{M(\bm{u},\bm{\pi})}+\bm{d}(\bm{v})\Big[\frac{1}{M(\bm{u},\bm{\pi})}-\frac{1}{M(\bm{v},\bm{\pi})}\Big]\right\|_2 \nonumber \\
    &\le \left\|\frac{\bm{d}(\bm{u})-\bm{d}(\bm{v})}{M(\bm{u},\bm{\pi})}\right\|_2+\left\|\bm{d}(\bm{v})\frac{M(\bm{v},\bm{\pi})-M(\bm{u},\bm{\pi})}{M(\bm{u},\bm{\pi})M(\bm{v},\bm{\pi})}\right\|_2 \nonumber \\
    &=\frac{\|\bm{d}(\bm{u})-\bm{d}(\bm{v})\|_2}{M(\bm{u},\bm{\pi})}+\|\bm{d}(\bm{v})\|_2\frac{|M(\bm{u},\bm{\pi})-M(\bm{v},\bm{\pi})|}{M(\bm{u},\bm{\pi})M(\bm{v},\bm{\pi})} \nonumber
\end{align}
Based on the preceding proved inequalities:
\begin{align}
    \label{eq40}
    \left\{
        \begin{aligned}
        &\|\bm{d}(\bm{u})-\bm{d}(\bm{v})\|_2\le \frac{\sqrt{K}(\sqrt{2}+1)}{q_\text{min}^s}\|\bm{u}-\bm{v}\|_2 \\
        &\|\bm{d}(\bm{u})\|_2 \le \frac{\sqrt{K}}{q_\text{min}^s} \\
        &|M(\bm{u},\bm{\pi})-M(\bm{v},\bm{\pi})| \le \frac{\sqrt{2}}{q_\text{min}^s}\|\bm{u}-\bm{v}\|_2 \\
        &M(\bm{u},\bm{\pi}) \ge \frac{\delta}{q_{\text{max}}^s}
        \end{aligned}
    \right.
\end{align}
The $\ell_2$-norm of the score function difference between the two observation $\bm{u}$ and $\bm{v}$ can be expressed as:
\begin{align}
    \label{eq41}
    \|\bm{s}(\bm{u};\tilde{\bm{\pi}})-&\bm{s}(\bm{v};\tilde{\bm{\pi}})\|_2 \\
    &\le \sqrt{K}\left[\frac{(\sqrt{2}+1)q_{\text{max}}^s}{q_{\text{min}}^s\delta}+\frac{\sqrt{2}(q_{\text{max}}^s)^2}{(q_{\text{min}}^s)^2\delta^2}\right]\|\bm{u}-\bm{v}\|_2 \nonumber
\end{align}
which implies a Lipschitz constant of $\bm{s}(\bm{U};\tilde{\bm{\pi}})$ is as shown in Eq. (\ref{eq32}).
\end{proof}

\subsection{Wasserstein bound under reference-OOD mismatch} \label{Section 4-3}
Let $Q_R$ and $Q_T$ respectively denote the output space distributions of the effective observation $\bm{U}$ conditioned on reference OOD samples and test time OOD samples:
\begin{align}
    \label{eq42}
    \left\{
        \begin{aligned}
        &Q_R=\mathcal L(\bm{U}\mid B_t=0, \text{ reference OOD}) \\
        &Q_T=\mathcal L(\bm{U}\mid B_t=0, \text{ test OOD})
        \end{aligned}
    \right.
\end{align}
where $B_t$ is a binary variable for test sample, and $B_t=0$ indicates the test sample belongs to the OOD class. Let $\widetilde{\bm{\pi}_R}$ and $\widetilde{\bm{\pi}_T}$ respectively denote the MAP solution under matched reference OOD and test OOD, and let $\rho_t^*$ denote the ground truth test time ID proportion.

\begin{theorem}
\label{Theorem 1}
(Reference-OOD Wasserstein upper bound): If the reference OOD model satisfies the following assumptions:

(\textbf{A1}): The ID class conditional distribution is identical under the matched and mismatched settings.

(\textbf{A2}): The source priors satisfy $0<q_{\min}^s\le q_l^s\le q_{\max}^s$ and the test priors satisfy $\pi_l\ge\delta>0$, for all $l\in\{1,\ldots,K+1\}$.

(\textbf{A3}): The score function $\bm{s}(\bm{U};\tilde{\bm{\pi}})$ satisfies the Lipschitz condition established in \textbf{Lemma \ref{Lamma 4}}.

(\textbf{A4}): The expected MAP objective corresponding to the mismatched test distribution is $\lambda$-strongly concave on the line segment connecting $\widetilde{\bm{\pi}_R}$ and $\widetilde{\bm{\pi}_T}$, i.e.,
\[
-\nabla_{\tilde{\bm{\pi}}}^2\mathcal J_T(\tilde{\bm{\pi}})\succeq\lambda \bm{I}_K, \qquad \lambda>0
\]
Then, the perturbation of the R-OOD-FMAPLS prior estimate caused by the reference-test OOD mismatch satisfies:
\begin{align}
    \label{eq43}
    \|\widetilde{\bm{\pi}_T}-\widetilde{\bm{\pi}_R}\|_2\le \frac{(1-\rho_t^*)L_s}{\lambda}W_1(Q_T,Q_R)
\end{align}
where $W_1(Q_T,Q_R)$ denotes the 1-Wasserstein distance between the reference and test OOD distributions in the effective observation space.
\end{theorem}
\begin{proof}
Define $P_{\mathrm{ID}}=\mathcal L(\bm{U}\mid B_t=1)$ as the distribution of the classifier outputs for ID samples. The matched and mismatched observation distribution can be written as:
\begin{align}
    \label{eq44}
    \left\{
        \begin{aligned}
        &P_R=\rho_t^*P_{\mathrm{ID}}+(1-\rho_t^*)Q_R \\
        &P_T=\rho_t^*P_{\mathrm{ID}}+(1-\rho_t^*)Q_T
        \end{aligned}
    \right.
\end{align}

Define the reference OOD and test OOD population MAP objectives as:
\begin{align}
    \label{eq45}
    \left\{
        \begin{aligned}
        &\mathcal J_R(\tilde{\bm{\pi}})=\mathbb E_{\bm{U}\sim P_R}\big[l(\bm{U};\tilde{\bm{\pi}})\big]+\frac{1}{N}\mathcal R_{\bm{\alpha}_R}(\tilde{\bm{\pi}}) \\
        &\mathcal J_T(\tilde{\bm{\pi}})=\mathbb E_{\bm{U}\sim P_T}\big[l(\bm{U};\tilde{\bm{\pi}})\big]+\frac{1}{N}\mathcal R_{\bm{\alpha}_T}(\tilde{\bm{\pi}})
        \end{aligned}
    \right.
\end{align}
where $l(\bm{U};\tilde{\bm{\pi}})$ is the single observation log-likelihood defined in Eq. (\ref{eq27}), $R_{\bm{\alpha}}(\tilde{\bm{\pi}})$ denotes the log-Dirichlet prior regularization, $\bm{\alpha}_R$ and $\bm{\alpha}_T$ represent the Dirichlet hyperparameters under match and mismatch conditions, respectively, as specified in Eq. (\ref{eq23}). Due to $\widetilde{\bm{\pi}_R}$ and $\widetilde{\bm{\pi}_T}$ are the solution of reference and test objective function, thus we have:
\begin{align}
    \label{eq46}
    \nabla_{\tilde{\bm{\pi}}}J_R(\widetilde{\bm{\pi}_R})=0, \quad \nabla_{\tilde{\bm{\pi}}}J_T(\widetilde{\bm{\pi}_T})=0
\end{align}
According to Assumption \textbf{\textit{A4}} and the Lagrange mean value theorem, the difference between $\nabla_{\tilde{\bm{\pi}}}\mathcal J_T(\tilde{\bm{\pi}})$ evaluated at $\widetilde{\bm{\pi}_R}$ and $\widetilde{\bm{\pi}_T}$ can be expressed as:
\begin{align}
    \label{eq47}
    &\nabla_{\tilde{\bm{\pi}}}J_T(\widetilde{\bm{\pi}_R})-\nabla_{\tilde{\bm{\pi}}}J_T(\widetilde{\bm{\pi}_T}) \\
    &=\nabla_{\tilde{\bm{\pi}}}J_T(\widetilde{\bm{\pi}_R})=\nabla_{\tilde{\bm{\pi}}}^2J_T(\overline{\bm{\pi}_R})(\widetilde{\bm{\pi}_R}-\widetilde{\bm{\pi}_T}) \nonumber
\end{align}
\vspace{-18pt}
\begin{align}
    \label{eq48}
    \|\widetilde{\bm{\pi}_T}-\widetilde{\bm{\pi}_R}\|_2 \le \frac{1}{\lambda}\|\nabla_{\tilde{\bm{\pi}}}J_T(\widetilde{\bm{\pi}_R})\|_2
\end{align}
where $\overline{\bm{\pi}_R}$ lies on the line segment connecting $\widetilde{\bm{\pi}_R}$ and $\widetilde{\bm{\pi}_T}$.

For a fixed Dirichlet hyperparameter vector \(\boldsymbol{\alpha}\) and according to the LSF update procedure, the partial derivative of the log-Dirichlet prior can be written as:
\begin{align}
    \left.\frac{\partial \mathcal R_{\boldsymbol{\alpha}}}{\partial\pi_j}\right|_{\boldsymbol{\alpha}=\hat{c_1}\boldsymbol{\pi}}&=\frac{\hat{c_1}\pi_j-1}{\pi_j}-\frac{\hat{c_1}\pi_{K+1}-1}{\pi_{K+1}} \\
    &=\frac1{\pi_{K+1}}-\frac1{\pi_j} \nonumber
\end{align}
\vspace{-12pt}
\begin{align}
    \frac{\partial \mathcal R_{\boldsymbol{\alpha}}}{\partial\widetilde{\boldsymbol{\pi}}}=b(\widetilde{\boldsymbol{\pi}})=\frac1{\pi_{K+1}}\mathbf1_K-[1/\pi_1,...,1/\pi_K]^\top
\end{align}
Based on that, we next calculate the gradient of the mismatched objective at the matched solution $\tilde{\pi}_R$:
\begin{align}
    \label{eq49}
    &\nabla_{\tilde{\bm{\pi}}}J_T(\widetilde{\bm{\pi}_R})=\nabla_{\tilde{\bm{\pi}}}J_T(\widetilde{\bm{\pi}_R})-\nabla_{\tilde{\bm{\pi}}}J_R(\widetilde{\bm{\pi}_R}) \\
    &=\mathbb E_{P_T}[\bm{s}(\bm{U};\widetilde{\bm{\pi}_R})]+\frac{1}{N}\bm{b}(\widetilde{\bm{\pi}_R})-\mathbb E_{P_R}[\bm{s}(\bm{U};\widetilde{\bm{\pi}_R})]-\frac{1}{N}\bm{b}(\widetilde{\bm{\pi}_R}) \nonumber \\
    &=\rho_t^*\mathbb E_{P_{\mathrm{ID}}}[\bm{s}(\bm{U};\widetilde{\bm{\pi}_R})]+(1-\rho_t^*)\mathbb E_{Q_T}[\bm{s}(\bm{U};\widetilde{\bm{\pi}_R})] \nonumber \\
    &-\rho_t^*\mathbb E_{P_{\mathrm{ID}}}[\bm{s}(\bm{U};\widetilde{\bm{\pi}_R})]-(1-\rho_t^*)\mathbb E_{Q_R}[\bm{s}(\bm{U};\widetilde{\bm{\pi}_R})] \nonumber \\
    &=(1-\rho_t^*)\left[\mathbb E_{Q_T}\bm{s}(\bm{U};\widetilde{\bm{\pi}_R})-\mathbb E_{Q_R}\bm{s}(\bm{U};\widetilde{\bm{\pi}_R})\right] \nonumber
\end{align}

For any unit vector $\bm{a}$, the scalar function $\bm a^T\bm{s}(\bm{U};\widetilde{\bm{\pi}_R})$ is also $L_s$-Lipschitz:
\begin{align}
    \label{eq50}
    &\left|\bm{a}^T[\bm{s}(\bm{u},\widetilde{\bm{\pi}_R})-\bm{s}(\bm{v},\widetilde{\bm{\pi}_R})]\right| \\
    &\le\|\bm{a}\|_2\|\bm{s}(\bm{u},\widetilde{\bm{\pi}_R})-\bm{s}(\bm{v},\widetilde{\bm{\pi}_R})\|_2 \le L_s\|\bm{u}-\bm{v}\| \nonumber
\end{align}
Therefore, applying the Kantorovich-Rubinstein dual representation of $W_1$ to each projected score function and then taking the supremum over all unit vectors yields \cite{Villani2021}:
\begin{align}
    \label{eq51}
    &\|\mathbb E_{Q_T}\bm{s}(\bm{U};\widetilde{\bm{\pi}_R})-\mathbb E_{Q_R}\bm{s}(\bm{U};\widetilde{\bm{\pi}_R})\|_2 \\
    &=\sup\limits_{\|\bm{a}\|_2=1}\left|\bm{a}^T\left[\mathbb E_{Q_T}\bm{s}(\bm{U};\widetilde{\bm{\pi}_R})-\mathbb E_{Q_R}\bm{s}(\bm{U};\widetilde{\bm{\pi}_R})\right]\right| \nonumber \\
    &=\sup\limits_{\|\bm{a}\|_2=1}\left|\mathbb E_{Q_T}\left[\bm{a}^T\bm{s}(\bm{U};\widetilde{\bm{\pi}_R})\right]-\mathbb E_{Q_R}\left[\bm{a}^T\bm{s}(\bm{U};\widetilde{\bm{\pi}_R})\right]\right| \nonumber \\
    % &\le \sup\limits_{\|\bm{a}\|_2=1}\text{Lip}(\bm{a}^T\cdot \bm{s})W_1(Q_T,Q_R) \nonumber \\
    % &\le \sup\limits_{\|\bm{a}\|_2=1}\|\bm{a}\|_2L_sW_1(Q_T,Q_R) \nonumber \\
    &\le L_sW_1(Q_T,Q_R) \nonumber
\end{align}
Substituting Eqs. (\ref{eq51}) and (\ref{eq49}) into Eq. (\ref{eq48}) finally yields Eq. (\ref{eq43}).
\end{proof}

\textbf{Theorem \ref{Theorem 1}} reveals that the sensitivity of R-OOD-FMAPLS to reference-test OOD mismatch is governed by the test OOD proportion $1-\rho_t^*$, the discrepancy between reference and test OOD distributions in the effective classifier output space $W_1(Q_T,Q_R)$, and the estimator intrinsic sensitivity $L_s/\lambda$. Therefore, the same reference-test OOD discrepancy can induce substantially different estimation biases depending on both the OOD proportion and the local identifiability of the target prior.

\begin{corollary}
\label{Corollary 1}
(Wasserstein bound for estimated ID proportion): According to the calculation of $\rho_t$ in Eq. (\ref{eq26}) and the Cauchy–Schwarz inequality, we have :
\begin{align}
    \label{eq52}
    \left|\rho_t^{T}-\rho_t^{R}\right|=|\bm{1}^T(\widetilde{\bm{\pi}_T}-\widetilde{\bm{\pi}_R})|\le\sqrt{K}\left\|\widetilde{\bm{\pi}_T}-\widetilde{\bm{\pi}_R}\right\|_2
\end{align}
Therefore:
\begin{align}
    \label{eq53}
    \left|\rho_t^{T}-\rho_t^{R}\right|\le\frac{\sqrt{K}(1-\rho_t^*)L_s}{\lambda}W_1(Q_T,Q_R)
\end{align}
\end{corollary}

\begin{corollary}
\label{Corollary 2}
(Wasserstein bound for estimated ID prior): According to the ID prior calculation in Eq. (\ref{eq26}) and the inequality $\|\widetilde{\bm{\pi}_R}\|_2\le\|\widetilde{\bm{\pi}_R}\|_1=\rho_t^R$, we can get:
\begin{align}
    \label{eq54}
    &\left\|\bm{\pi}_T^{\text{ID}}-\bm{\pi}_R^{\text{ID}}\right\|_2=\left\|\frac{\widetilde{\bm{\pi}_T}}{\rho_t^T}-\frac{\widetilde{\bm{\pi}_R}}{\rho_t^R}\right\|_2 \\
    &=\left\|\frac{\widetilde{\bm{\pi}_T}-\widetilde{\bm{\pi}_R}}{\rho_t^T}+\frac{\widetilde{\bm{\pi}_R}\left(\rho_t^R-\rho_t^T\right)}{\rho_t^R\rho_t^T}\right\|_2 \nonumber \\
    &\le \frac{\left\|\widetilde{\bm{\pi}_T}-\widetilde{\bm{\pi}_R}\right\|_2}{\rho_t^T}+\frac{\left\|\widetilde{\bm{\pi}_R}\right\|_2}{\rho_t^R\rho_t^T}\left|\rho_t^T-\rho_t^R\right| \nonumber \\
    &\le \frac{\left\|\widetilde{\bm{\pi}_T}-\widetilde{\bm{\pi}_R}\right\|_2+\left|\rho_t^T-\rho_t^R\right|}{\rho_t^T} \le \frac{\left\|\widetilde{\bm{\pi}_T}-\widetilde{\bm{\pi}_R}\right\|_2+\left|\rho_t^T-\rho_t^R\right|}{\rho_{\min}} \nonumber
\end{align}
Therefore:
\begin{align}
    \label{eq55}
    \left\|\bm{\pi}_T^{\text{ID}}-\bm{\pi}_R^{\text{ID}}\right\|_2\le \frac{(\sqrt{K}+1)(1-\rho_t^*)L_s}{\rho_{\min}\lambda}W_1(Q_T,Q_R)
\end{align}
where $\rho_{\min}$ is a positive value and satisifies $\rho_{\min}\le\min\{\rho_t^R,\rho_t^T\}$.
\end{corollary}

\section{Experiments and Numerical Results} \label{Section 5}
\textbf{Datasets}: We train the ID classifier on CIFAR10 and CIFAR100 datasets \cite{Krizhevsky2009}, while using samples of ImageNet \cite{Deng2009}, MNIST \cite{LeCun1998}, SVHN \cite{Netzer2011}, Texture \cite{Cimpoi2014}, and Places \cite{Zhou2017} as OOD datasets. Following OOD evaluation protocols, these OOD datasets are divided into near- and far-OOD according to their semantic discrepancy from the corresponding ID dataset \cite{Zhang2023}. Details of the ID/OOD dataset pairings are summarized in Tab.~\ref{Table 1}.

\begin{table}[!t]
\centering
\vspace{-6pt}
\caption{Illustration of ID/OOD datasets.}
\vspace{-6pt}
\setlength{\tabcolsep}{5pt}
{\small
\begin{tabular}{c|c|c}
\toprule % 顶部横线
ID Dataset & \multicolumn{2}{c}{OOD Dataset} \\
\midrule % 中间横线
\multirow{2}{*}{CIFAR10}
& Near & CIFAR100, ImageNet \\
\cmidrule(r){2-3}
& Far & MNIST, SVHN, Texture, Places \\
\midrule
\multirow{2}{*}{CIFAR100}
& Near & CIFAR10, ImageNet \\
\cmidrule(r){2-3}
& Far & MNIST, SVHN, Texture, Places \\
\bottomrule % 底部横线
\end{tabular}
}
\label{Table 1}
\vspace{-8pt}
\end{table}

\begin{table*}[!b]
\centering
\vspace{-10pt}
\caption{KL divergence ($\downarrow$) of label shift estimation algorithms on CIFAR10 dataset under shuffled long-tail ID priors. Open-set label shift estimation results that outperform the Baseline method are shaded in \colorbox{gray!30}{gray}, and the best reference open-set results are further highlighted in \textbf{bold}.}
\vspace{-5pt}
{\small
\setlength{\tabcolsep}{0.2pt}
\begin{tabular}{c|c|ccc|ccc|ccc} % 指定表格列数和对齐方式
\toprule % 顶部横线
\multicolumn{2}{c|}{Training Dataset} & \multicolumn{9}{c}{CIFAR10-LT-10} \\
\midrule % 中间横线
\multicolumn{2}{c|}{Test ID Dataset} & \multicolumn{3}{c|}{CIFAR10-Shuffle-LT-30} & \multicolumn{3}{c|}{CIFAR10-Shuffle-LT-20} & \multicolumn{3}{c}{CIFAR10-Shuffle-LT-10} \\
\midrule % 中间横线
\multicolumn{2}{c|}{Test OOD Ratio} & 0.1 & 0.2 & 0.3 & 0.1 & 0.2 & 0.3 & 0.1 & 0.2 & 0.3 \\
\midrule % 中间横线
\multicolumn{2}{c|}{Baseline} & 0.434 & 0.434 & 0.434 & 0.357 & 0.357 & 0.357 & 0.231 & 0.231 & 0.231 \\
\midrule % 中间横线
\multicolumn{11}{c}{ID/OOD classifier: Ash} \\
\midrule % 中间横线
\multirow{2}{*}{\shortstack{OOD- \\ MAPLS}}
& Near & \cellcolor{gray!30} $0.034_{\pm 0.010}$ & \cellcolor{gray!30} $0.036_{\pm 0.010}$ & \cellcolor{gray!30} $0.049_{\pm 0.022}$ & \cellcolor{gray!30} $0.027_{\pm 0.012}$ & \cellcolor{gray!30} $0.039_{\pm 0.017}$ & \cellcolor{gray!30} $0.048_{\pm 0.014}$ & \cellcolor{gray!30} $0.016_{\pm 0.008}$ & \cellcolor{gray!30} $0.025_{\pm 0.011}$ & \cellcolor{gray!30} $0.030_{\pm 0.008}$ \\
& Far & \cellcolor{gray!30} $0.037_{\pm 0.011}$ & \cellcolor{gray!30} $0.052_{\pm 0.014}$ & \cellcolor{gray!30} $0.064_{\pm 0.029}$ & \cellcolor{gray!30} $0.031_{\pm 0.012}$ & \cellcolor{gray!30} $0.049_{\pm 0.021}$ & \cellcolor{gray!30} $0.064_{\pm 0.020}$ & \cellcolor{gray!30} $0.018_{\pm 0.009}$ & \cellcolor{gray!30} $0.035_{\pm 0.014}$ & \cellcolor{gray!30} $0.048_{\pm 0.014}$ \\
\midrule % 中间横线
\multirow{2}{*}{\shortstack{R-OOD- \\ FMAPLS}}
& Near & \cellcolor{gray!30} $\bm{0.017}_{\pm 0.011}$ & \cellcolor{gray!30} $\bm{0.033}_{\pm 0.027}$ & \cellcolor{gray!30} $\bm{0.039}_{\pm 0.025}$ & \cellcolor{gray!30} $\bm{0.016}_{\pm 0.017}$ & \cellcolor{gray!30} $\bm{0.031}_{\pm 0.023}$ & \cellcolor{gray!30} $\bm{0.046}_{\pm 0.047}$ & \cellcolor{gray!30} $\bm{0.010}_{\pm 0.009}$ & \cellcolor{gray!30} $\bm{0.022}_{\pm 0.015}$ & \cellcolor{gray!30} $\bm{0.022}_{\pm 0.008}$ \\
& Far & \cellcolor{gray!30} $\bm{0.023}_{\pm 0.012}$ & \cellcolor{gray!30} $\bm{0.042}_{\pm 0.027}$ & \cellcolor{gray!30} $\bm{0.062}_{\pm 0.026}$ & \cellcolor{gray!30} $\bm{0.022}_{\pm 0.016}$ & \cellcolor{gray!30} $\bm{0.045}_{\pm 0.024}$ & \cellcolor{gray!30} $\bm{0.062}_{\pm 0.047}$ & \cellcolor{gray!30} $\bm{0.014}_{\pm 0.009}$ & \cellcolor{gray!30} $\bm{0.032}_{\pm 0.017}$ & \cellcolor{gray!30} $\bm{0.036}_{\pm 0.015}$ \\
\midrule % 中间横线
\multicolumn{11}{c}{ID/OOD classifier: MLS} \\
\midrule % 中间横线
\multirow{2}{*}{\shortstack{OOD- \\ MAPLS}}
& Near & \cellcolor{gray!30} $0.032_{\pm 0.008}$ & \cellcolor{gray!30} $0.038_{\pm 0.013}$ & \cellcolor{gray!30} $0.039_{\pm 0.018}$ & \cellcolor{gray!30} $0.023_{\pm 0.005}$ & \cellcolor{gray!30} $0.037_{\pm 0.016}$ & \cellcolor{gray!30} $0.034_{\pm 0.013}$ & \cellcolor{gray!30} $0.015_{\pm 0.005}$ & \cellcolor{gray!30} $0.018_{\pm 0.007}$ & \cellcolor{gray!30} $0.023_{\pm 0.003}$ \\
& Far & \cellcolor{gray!30} $0.037_{\pm 0.008}$ & \cellcolor{gray!30} $0.050_{\pm 0.016}$ & \cellcolor{gray!30} $0.059_{\pm 0.022}$ & \cellcolor{gray!30} $0.023_{\pm 0.005}$ & \cellcolor{gray!30} $0.048_{\pm 0.020}$ & \cellcolor{gray!30} $0.052_{\pm 0.023}$ & \cellcolor{gray!30} $0.018_{\pm 0.006}$ & \cellcolor{gray!30} $0.030_{\pm 0.007}$ & \cellcolor{gray!30} $0.043_{\pm 0.007}$ \\
\midrule % 中间横线
\multirow{2}{*}{\shortstack{R-OOD- \\ FMAPLS}}
& Near & \cellcolor{gray!30} $\bm{0.014}_{\pm 0.007}$ & \cellcolor{gray!30} $\bm{0.020}_{\pm 0.010}$ & \cellcolor{gray!30} $\bm{0.022}_{\pm 0.013}$ & \cellcolor{gray!30} $\bm{0.010}_{\pm 0.005}$ & \cellcolor{gray!30} $\bm{0.022}_{\pm 0.014}$ & \cellcolor{gray!30} $\bm{0.019}_{\pm 0.011}$ & \cellcolor{gray!30} $\bm{0.008}_{\pm 0.004}$ & \cellcolor{gray!30} $\bm{0.010}_{\pm 0.006}$ & \cellcolor{gray!30} $\bm{0.017}_{\pm 0.003}$ \\
& Far & \cellcolor{gray!30} $\bm{0.021}_{\pm 0.007}$ & \cellcolor{gray!30} $\bm{0.037}_{\pm 0.013}$ & \cellcolor{gray!30} $\bm{0.049}_{\pm 0.019}$ & \cellcolor{gray!30} $\bm{0.012}_{\pm 0.005}$ & \cellcolor{gray!30} $\bm{0.038}_{\pm 0.019}$ & \cellcolor{gray!30} $\bm{0.044}_{\pm 0.022}$ & \cellcolor{gray!30} $\bm{0.013}_{\pm 0.005}$ & \cellcolor{gray!30} $\bm{0.026}_{\pm 0.006}$ & \cellcolor{gray!30} $\bm{0.040}_{\pm 0.007}$ \\
\midrule % 中间横线
\multicolumn{11}{c}{ID/OOD classifier: ReAct} \\
\midrule % 中间横线
\multirow{2}{*}{\shortstack{OOD- \\ MAPLS}}
& Near & \cellcolor{gray!30} $0.036_{\pm 0.006}$ & \cellcolor{gray!30} $0.043_{\pm 0.013}$ & \cellcolor{gray!30} $0.056_{\pm 0.015}$ & \cellcolor{gray!30} $0.033_{\pm 0.012}$ & \cellcolor{gray!30} $0.043_{\pm 0.013}$ & \cellcolor{gray!30} $0.044_{\pm 0.016}$ & \cellcolor{gray!30} $0.019_{\pm 0.005}$ & \cellcolor{gray!30} $0.024_{\pm 0.008}$ & \cellcolor{gray!30} $0.030_{\pm 0.016}$ \\
& Far & \cellcolor{gray!30} $0.040_{\pm 0.008}$ & \cellcolor{gray!30} $0.050_{\pm 0.017}$ & \cellcolor{gray!30} $0.072_{\pm 0.020}$ & \cellcolor{gray!30} $0.038_{\pm 0.013}$ & \cellcolor{gray!30} $0.054_{\pm 0.018}$ & \cellcolor{gray!30} $0.064_{\pm 0.020}$ & \cellcolor{gray!30} $0.023_{\pm 0.006}$ & \cellcolor{gray!30} $0.037_{\pm 0.012}$ & \cellcolor{gray!30} $0.048_{\pm 0.019}$ \\
\midrule % 中间横线
\multirow{2}{*}{\shortstack{R-OOD- \\ FMAPLS}}
& Near & \cellcolor{gray!30} $\bm{0.018}_{\pm 0.005}$ & \cellcolor{gray!30} $\bm{0.025}_{\pm 0.011}$ & \cellcolor{gray!30} $\bm{0.036}_{\pm 0.014}$ & \cellcolor{gray!30} $\bm{0.018}_{\pm 0.011}$ & \cellcolor{gray!30} $\bm{0.028}_{\pm 0.012}$ & \cellcolor{gray!30} $\bm{0.030}_{\pm 0.015}$ & \cellcolor{gray!30} $\bm{0.012}_{\pm 0.004}$ & \cellcolor{gray!30} $\bm{0.016}_{\pm 0.006}$ & \cellcolor{gray!30} $\bm{0.023}_{\pm 0.012}$ \\
& Far & \cellcolor{gray!30} $\bm{0.024}_{\pm 0.007}$ & \cellcolor{gray!30} $\bm{0.037}_{\pm 0.015}$ & \cellcolor{gray!30} $\bm{0.060}_{\pm 0.020}$ & \cellcolor{gray!30} $\bm{0.025}_{\pm 0.012}$ & \cellcolor{gray!30} $\bm{0.044}_{\pm 0.017}$ & \cellcolor{gray!30} $\bm{0.058}_{\pm 0.019}$ & \cellcolor{gray!30} $\bm{0.017}_{\pm 0.005}$ & \cellcolor{gray!30} $\bm{0.033}_{\pm 0.010}$ & \cellcolor{gray!30} $\bm{0.047}_{\pm 0.015}$ \\
\bottomrule % 底部横线
\end{tabular}
}
\label{Table 2}
\end{table*}

\textbf{Label shift set up}: For the ID classifier $\bm{f}(x)$, we apply ResNet-18 \cite{He2016}, and for the ID/OOD classifier $h(x)$, we adopt three widely used scoring methods, including MLS \cite{Vaze2022}, ReAct \cite{Sun2021}, and Ash \cite{Djurisic2023}, and normalize their outputs to $[0,1]$ before ID proportion estimation. The reference OOD noise intensity $\gamma$ for CIFAR10 and CIFAR100 are respectively set as 0.2 and 0.1. To simulate changes in class priors between training and test distributions under label shift, we train the ID classifier using a standard long-tailed prior with imbalance ratio $\zeta_s=10$ \cite{Liu2019}, while constructing the test prior from either a shuffled long-tailed or a Dirichlet distribution. The class frequency vector of the training dataset $\bm{n_{s}}$ and test dataset $\bm{n_{t}}$ can be written as:
\begin{equation}
    \label{eq64}
    \bm{n}_{s} = f_{LT}(\bm{N_{s}}, \zeta_s, K) = \lfloor \bm{N_{s}} \left(1/\zeta_s\right)^{\frac{i-1}{K-1}}\rfloor,\;i=1,...,K
\end{equation}
\begin{equation}
    \label{eq65}
    \bm{n}_{t}^{(l)} = \left\{
        \begin{aligned}
        & \sigma(f_{LT}(\bm{N_{t}}, \zeta_t, K))\;\;\;\;l=\text{shuffle}\\
        & \lfloor \bm{N_{t}} \circ \mathrm{Dir}(\bm{\alpha}) \rfloor\;\;\;\;\;\;\;\;\;\;l=\text{Dirichlet}
    \end{aligned}
    \right.
\end{equation}
where $\zeta_s$ and $\zeta_t$ respectively represent training and test long-tail imbalance ratio, $\bm{N_{s}}$ and $\bm{N_{t}}$ denote the number of samples per class in the original training and test datasets, respectively. The operator $\sigma(\cdot)$ represents a shuffle function, the symbol $\circ$ indicates element-wise multiplication, and $\lfloor\cdot\rfloor$ is the floor operator. It is worth noting that the shuffled long-tail prior is used to examine algorithm robustness under severe class imbalance, while the Dirichlet prior is used to evaluate adaptability to high prior uncertainty scenarios. For all MAP-EM-based experiments, the maximum iteration number is set to $T_{\text{max}}=100$ and for the LSF parameter, we set it as $c_1=500\cdot K$.

\begin{table*}[!t]
\centering
% \vspace{-20pt}
\caption{KL divergence ($\downarrow$) of label shift estimation algorithms on CIFAR100 dataset under Dirichlet ID priors. Open-set label shift estimation results that outperform the Baseline method are shaded in \colorbox{gray!30}{gray}, and the best reference open-set results are further highlighted in \textbf{bold}.}
\vspace{-5pt}
{\small
\setlength{\tabcolsep}{0.2pt}
\begin{tabular}{c|c|ccc|ccc|ccc} % 指定表格列数和对齐方式
\toprule % 顶部横线
\multicolumn{2}{c|}{Training Dataset} & \multicolumn{9}{c}{CIFAR100-LT-10} \\
\midrule % 中间横线
\multicolumn{2}{c|}{Test ID Dataset} & \multicolumn{3}{c|}{CIFAR100-Dirichlet-1.5} & \multicolumn{3}{c|}{CIFAR100-Dirichlet-2.0} & \multicolumn{3}{c}{CIFAR100-Dirichlet-2.5} \\
\midrule % 中间横线
\multicolumn{2}{c|}{Test OOD ratio} & 0.1 & 0.2 & 0.3 & 0.1 & 0.2 & 0.3 & 0.1 & 0.2 & 0.3 \\
\midrule % 中间横线
\multicolumn{2}{c|}{Baseline} & $0.252_{\pm 0.025}$ & $0.257_{\pm 0.035}$ & $0.273_{\pm 0.029}$ & $0.206_{\pm 0.023}$ & $0.206_{\pm 0.027}$ & $0.210_{\pm 0.026}$ & $0.173_{\pm 0.026}$ & $0.172_{\pm 0.023}$ & $0.166_{\pm 0.016}$ \\
\midrule % 中间横线
\multicolumn{11}{c}{ID/OOD classifier: Ash} \\
\midrule % 中间横线
\multirow{2}{*}{\shortstack{OOD- \\ MAPLS}}
& Near & \cellcolor{gray!30} $0.099_{\pm 0.018}$ & \cellcolor{gray!30} $0.117_{\pm 0.014}$ & \cellcolor{gray!30} $0.135_{\pm 0.015}$ & \cellcolor{gray!30} $0.102_{\pm 0.022}$ & \cellcolor{gray!30} $0.105_{\pm 0.023}$ & \cellcolor{gray!30} $0.120_{\pm 0.019}$ & \cellcolor{gray!30} $0.106_{\pm 0.028}$ & \cellcolor{gray!30} $0.108_{\pm 0.017}$ & \cellcolor{gray!30} $0.120_{\pm 0.026}$ \\
& Far & \cellcolor{gray!30} $0.110_{\pm 0.019}$ & \cellcolor{gray!30} $0.146_{\pm 0.016}$ & \cellcolor{gray!30} $0.188_{\pm 0.029}$ & \cellcolor{gray!30} $0.111_{\pm 0.021}$ & \cellcolor{gray!30} $0.128_{\pm 0.031}$ & \cellcolor{gray!30} $0.168_{\pm 0.033}$ & \cellcolor{gray!30} $0.117_{\pm 0.028}$ & \cellcolor{gray!30} $0.136_{\pm 0.022}$ & \cellcolor{gray!30} $0.175_{\pm 0.032}$ \\
\midrule % 中间横线
\multirow{2}{*}{\shortstack{R-OOD- \\ FMAPLS}}
& Near & \cellcolor{gray!30} $\bm{0.079}_{\pm 0.014}$ & \cellcolor{gray!30} $\bm{0.093}_{\pm 0.005}$ & \cellcolor{gray!30} $\bm{0.113}_{\pm 0.013}$ & \cellcolor{gray!30} $\bm{0.078}_{\pm 0.016}$ & \cellcolor{gray!30} $\bm{0.072}_{\pm 0.013}$ & \cellcolor{gray!30} $\bm{0.088}_{\pm 0.010}$ & \cellcolor{gray!30} $\bm{0.067}_{\pm 0.015}$ & \cellcolor{gray!30} $\bm{0.070}_{\pm 0.009}$ & \cellcolor{gray!30} $\bm{0.084}_{\pm 0.016}$ \\
& Far & \cellcolor{gray!30} $\bm{0.090}_{\pm 0.015}$ & \cellcolor{gray!30} $\bm{0.121}_{\pm 0.009}$ & \cellcolor{gray!30} $\bm{0.162}_{\pm 0.019}$ & \cellcolor{gray!30} $\bm{0.087}_{\pm 0.015}$ & \cellcolor{gray!30} $\bm{0.097}_{\pm 0.018}$ & \cellcolor{gray!30} $\bm{0.134}_{\pm 0.017}$ & \cellcolor{gray!30} $\bm{0.078}_{\pm 0.015}$ & \cellcolor{gray!30} $\bm{0.096}_{\pm 0.013}$ & \cellcolor{gray!30} $\bm{0.137}_{\pm 0.012}$ \\
\midrule % 中间横线
\multicolumn{11}{c}{ID/OOD classifier: MLS} \\
\midrule % 中间横线
\multirow{2}{*}{\shortstack{OOD- \\ MAPLS}}
& Near & \cellcolor{gray!30} $0.092_{\pm 0.025}$ & \cellcolor{gray!30} $0.103_{\pm 0.019}$ & \cellcolor{gray!30} $0.118_{\pm 0.029}$ & \cellcolor{gray!30} $0.100_{\pm 0.015}$ & \cellcolor{gray!30} $0.103_{\pm 0.015}$ & \cellcolor{gray!30} $0.107_{\pm 0.014}$ & \cellcolor{gray!30} $0.090_{\pm 0.020}$ & \cellcolor{gray!30} $0.104_{\pm 0.012}$ & \cellcolor{gray!30} $0.119_{\pm 0.011}$ \\
& Far & \cellcolor{gray!30} $0.106_{\pm 0.026}$ & \cellcolor{gray!30} $0.141_{\pm 0.020}$ & \cellcolor{gray!30} $0.188_{\pm 0.033}$ & \cellcolor{gray!30} $0.116_{\pm 0.014}$ & \cellcolor{gray!30} $0.145_{\pm 0.023}$ & \cellcolor{gray!30} $0.174_{\pm 0.026}$ & \cellcolor{gray!30} $0.104_{\pm 0.020}$ & \cellcolor{gray!30} $0.147_{\pm 0.014}$ & \cellcolor{gray!30} $0.183_{\pm 0.024}$ \\
\midrule % 中间横线
\multirow{2}{*}{\shortstack{R-OOD- \\ FMAPLS}}
& Near & \cellcolor{gray!30} $\bm{0.075}_{\pm 0.010}$ & \cellcolor{gray!30} $\bm{0.092}_{\pm 0.018}$ & \cellcolor{gray!30} $\bm{0.097}_{\pm 0.013}$ & \cellcolor{gray!30} $\bm{0.069}_{\pm 0.012}$ & \cellcolor{gray!30} $\bm{0.077}_{\pm 0.009}$ & \cellcolor{gray!30} $\bm{0.081}_{\pm 0.010}$ & \cellcolor{gray!30} $\bm{0.061}_{\pm 0.017}$ & \cellcolor{gray!30} $\bm{0.070}_{\pm 0.009}$ & \cellcolor{gray!30} $\bm{0.079}_{\pm 0.011}$ \\
& Far & \cellcolor{gray!30} $\bm{0.086}_{\pm 0.011}$ & \cellcolor{gray!30} $\bm{0.120}_{\pm 0.017}$ & \cellcolor{gray!30} $\bm{0.156}_{\pm 0.016}$ & \cellcolor{gray!30} $\bm{0.081}_{\pm 0.010}$ & \cellcolor{gray!30} $\bm{0.111}_{\pm 0.012}$ & \cellcolor{gray!30} $\bm{0.137}_{\pm 0.017}$ & \cellcolor{gray!30} $\bm{0.073}_{\pm 0.016}$ & \cellcolor{gray!30} $\bm{0.103}_{\pm 0.009}$ & \cellcolor{gray!30} $\bm{0.132}_{\pm 0.016}$ \\
\midrule % 中间横线
\multicolumn{11}{c}{ID/OOD classifier: ReAct} \\
\midrule % 中间横线
\multirow{2}{*}{\shortstack{OOD- \\ MAPLS}}
& Near & \cellcolor{gray!30} $0.099_{\pm 0.019}$ & \cellcolor{gray!30} $0.101_{\pm 0.017}$ & \cellcolor{gray!30} $0.110_{\pm 0.019}$ & \cellcolor{gray!30} $0.091_{\pm 0.018}$ & \cellcolor{gray!30} $0.101_{\pm 0.024}$ & \cellcolor{gray!30} $0.109_{\pm 0.020}$ & \cellcolor{gray!30} $0.086_{\pm 0.011}$ & \cellcolor{gray!30} $0.096_{\pm 0.015}$ & \cellcolor{gray!30} $0.114_{\pm 0.016}$ \\
& Far & \cellcolor{gray!30} $0.115_{\pm 0.020}$ & \cellcolor{gray!30} $0.145_{\pm 0.016}$ & \cellcolor{gray!30} $0.178_{\pm 0.016}$ & \cellcolor{gray!30} $0.105_{\pm 0.017}$ & \cellcolor{gray!30} $0.143_{\pm 0.023}$ & \cellcolor{gray!30} $0.174_{\pm 0.029}$ & \cellcolor{gray!30} $0.100_{\pm 0.010}$ & \cellcolor{gray!30} $0.136_{\pm 0.020}$ & \cellcolor{gray!30} $0.181_{\pm 0.027}$ \\
\midrule % 中间横线
\multirow{2}{*}{\shortstack{R-OOD- \\ FMAPLS}}
& Near & \cellcolor{gray!30} $\bm{0.079}_{\pm 0.011}$ & \cellcolor{gray!30} $\bm{0.091}_{\pm 0.019}$ & \cellcolor{gray!30} $\bm{0.104}_{\pm 0.015}$ & \cellcolor{gray!30} $\bm{0.069}_{\pm 0.010}$ & \cellcolor{gray!30} $\bm{0.076}_{\pm 0.008}$ & \cellcolor{gray!30} $\bm{0.084}_{\pm 0.012}$ & \cellcolor{gray!30} $\bm{0.059}_{\pm 0.012}$ & \cellcolor{gray!30} $\bm{0.067}_{\pm 0.007}$ & \cellcolor{gray!30} $\bm{0.080}_{\pm 0.005}$ \\
& Far & \cellcolor{gray!30} $\bm{0.091}_{\pm 0.010}$ & \cellcolor{gray!30} $\bm{0.124}_{\pm 0.020}$ & \cellcolor{gray!30} $\bm{0.152}_{\pm 0.010}$ & \cellcolor{gray!30} $\bm{0.079}_{\pm 0.009}$ & \cellcolor{gray!30} $\bm{0.110}_{\pm 0.011}$ & \cellcolor{gray!30} $\bm{0.135}_{\pm 0.017}$ & \cellcolor{gray!30} $\bm{0.070}_{\pm 0.011}$ & \cellcolor{gray!30} $\bm{0.098}_{\pm 0.012}$ & \cellcolor{gray!30} $\bm{0.135}_{\pm 0.015}$ \\
\bottomrule % 底部横线
\end{tabular}
}
\label{Table 3}
\vspace{-10pt}
\end{table*}

\textbf{Baselines}: We compare the proposed R-OOD-FMAPLS algorithm with two Bayesian-based close-set label shift estimation methods, including MAPLS \cite{Ye2024}, and FMAPLS \cite{Hu2025}, as well as the recent open-set baseline OOD-MAPLS \cite{Ye2025}. We also consider a simple Baseline method that does not explicitly estimate open-set label shift. Specifically, this method assumes a uniform prior over ID classes and equal proportions of ID and OOD samples at test time, serving as a naive but practical reference in the absence of a dedicated open-set label shift estimator. These comparisons allow us to examine whether explicitly modeling the probability distributions and incorporating adaptive Dirichlet regularization can improve estimation performance under reference open-set label shift. All results are averaged over 10 independent Monte Carlo trials, where the test ID priors are randomly sampled from shuffled long-tail or Dirichlet distributions.

\textbf{Evaluation Metrics}: We evaluate the proposed method from two aspects. First, to measure the accuracy of test ID prior estimation, we calculate KL divergence between the ground truth ID prior probability $\bm{\pi}^{\text{true}}$ and the estimated ID prior $\bm{\pi}^{\text{ID}}$ \cite{Csiszar1975}:
\begin{align}
    \label{eq66}
    D_{\mathrm{KL}}(\bm{\pi}^{\text{true}}\|\bm{\pi}^{\text{ID}}) = \sum_{j=1}^{K} \pi^{\text{true}}_j \log \frac{\pi^{\text{true}}_j}{\pi_j^{\text{ID}}}
\end{align}
where a smaller value indicates that the estimated class prior is closer to the true test time ID prior. Second, to evaluate the estimation accuracy of the ID proportion, we compare the estimated ID proportion $\rho_t$ with the ground truth $\rho_t^{\text{true}}$.

\subsection{ID prior KL divergence comparison} \label{Section 5-1}

Tabs.~\ref{Table 2} and~\ref{Table 3} compare the KL divergence between the estimated and ground truth ID class priors under shuffled long-tail and Dirichlet distributed label shifts, respectively. Across all evaluated datasets, OOD ratios, and ID/OOD scoring methods, both OOD-MAPLS and the proposed R-OOD-FMAPLS consistently and substantially outperform the Baseline method. This demonstrates the effectiveness of incorporating prior regularization through a high-dimensional Dirichlet distribution for test time ID prior estimation. More importantly, compared with OOD-MAPLS, which employs non-adaptive Dirichlet hyperparameters, R-OOD-FMAPLS achieves consistently lower KL divergence across all evaluated configurations. For instance, on CIFAR10-Shuffle-LT-30 with an OOD ratio of 0.1, the KL divergence obtained using MLS decreases from 0.032 to 0.014 for near-OOD samples and from 0.037 to 0.021 for far-OOD samples. These improvements indicate that adaptively regularizing target prior estimation allows the prior distribution to adapt its shape and concentration according to the observed test data, thereby providing greater flexibility in representing highly imbalanced and uncertain test time class priors. Furthermore, the consistent improvements on CIFAR100 under Dirichlet distributed label shifts suggest that the proposed adaptive Bayesian framework remains effective in higher-dimensional classification settings with more complex target prior distributions.

As the OOD ratio increases from 0.1 to 0.3, the KL divergence generally increases for both methods, reflecting the growing difficulty of recovering ID class priors from increasingly OOD contaminated observations. This behavior can be attributed to the reduced relative contribution of ID samples and the uncertainty introduced by the OOD component during joint prior estimation. Nevertheless, R-OOD-FMAPLS consistently maintains lower KL divergence than OOD-MAPLS, demonstrating its ability to mitigate estimation errors under challenging open-set conditions. In addition, the improvements are observed for both near-OOD and far-OOD samples using Ash, MLS, and ReAct, indicating that the benefits of adaptive Dirichlet regularization are not restricted to a particular OOD distribution or ID/OOD scoring method. Overall, these results demonstrate that jointly modeling ID class priors and OOD proportions within a Bayesian framework, together with adaptive Dirichlet hyperparameter regularization, improves estimation accuracy and provides greater robustness across diverse reference open-set label shift scenarios.

\subsection{ID proportion estimation} \label{Section 5-2}
\begin{figure*}[t]
    \centering
    \vspace{-14pt}
    \subfloat[]{\includegraphics[width=3.5in]{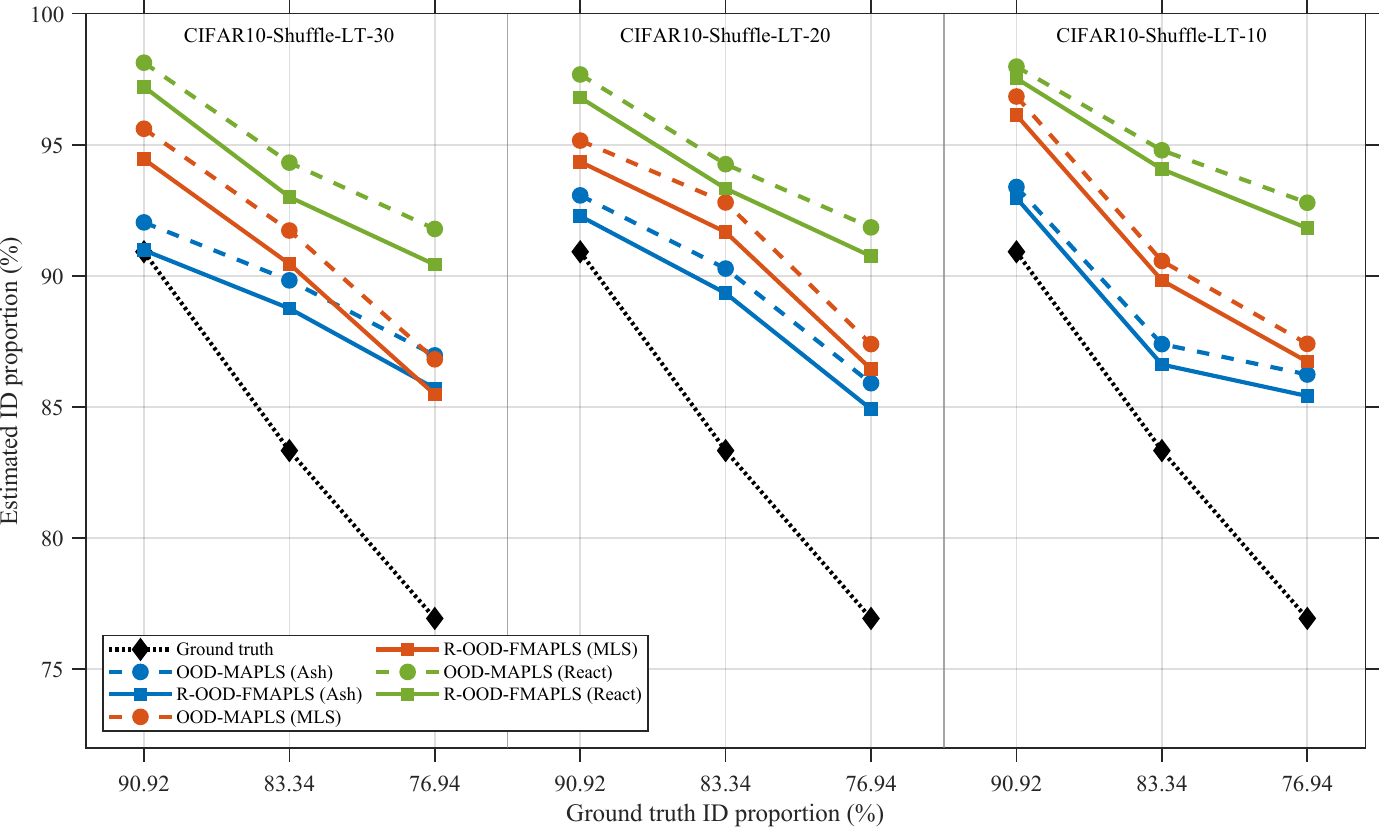}%
    \label{Fig4_first}}
    \hfil
    \subfloat[]{\includegraphics[width=3.5in]{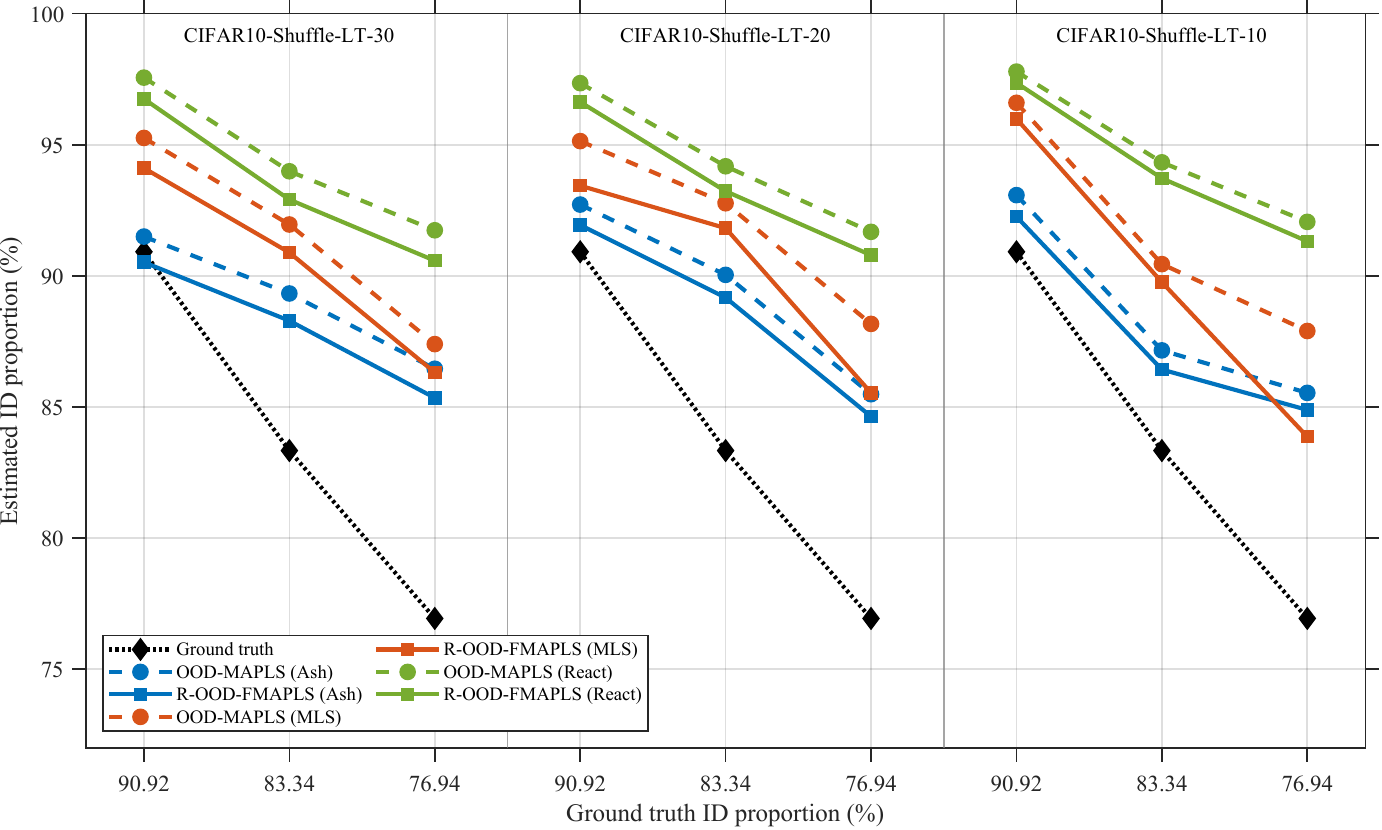}%
    \label{Fig4_second}}
    \vspace{-6pt}
    \caption{ID proportion estimation on CIFAR10 under shuffled long-tail test priors with different $\zeta_t$ and OOD ratios. The results are evaluated using Ash, MLS, and ReAct as ID/OOD scoring methods. (a)~Near-OOD samples. (b)~Far-OOD samples.}
    \label{Figure4}
    \vspace{-10pt}
\end{figure*}
\begin{figure*}[t]
    \centering
    \vspace{-14pt}
    \subfloat[]{\includegraphics[width=3.5in]{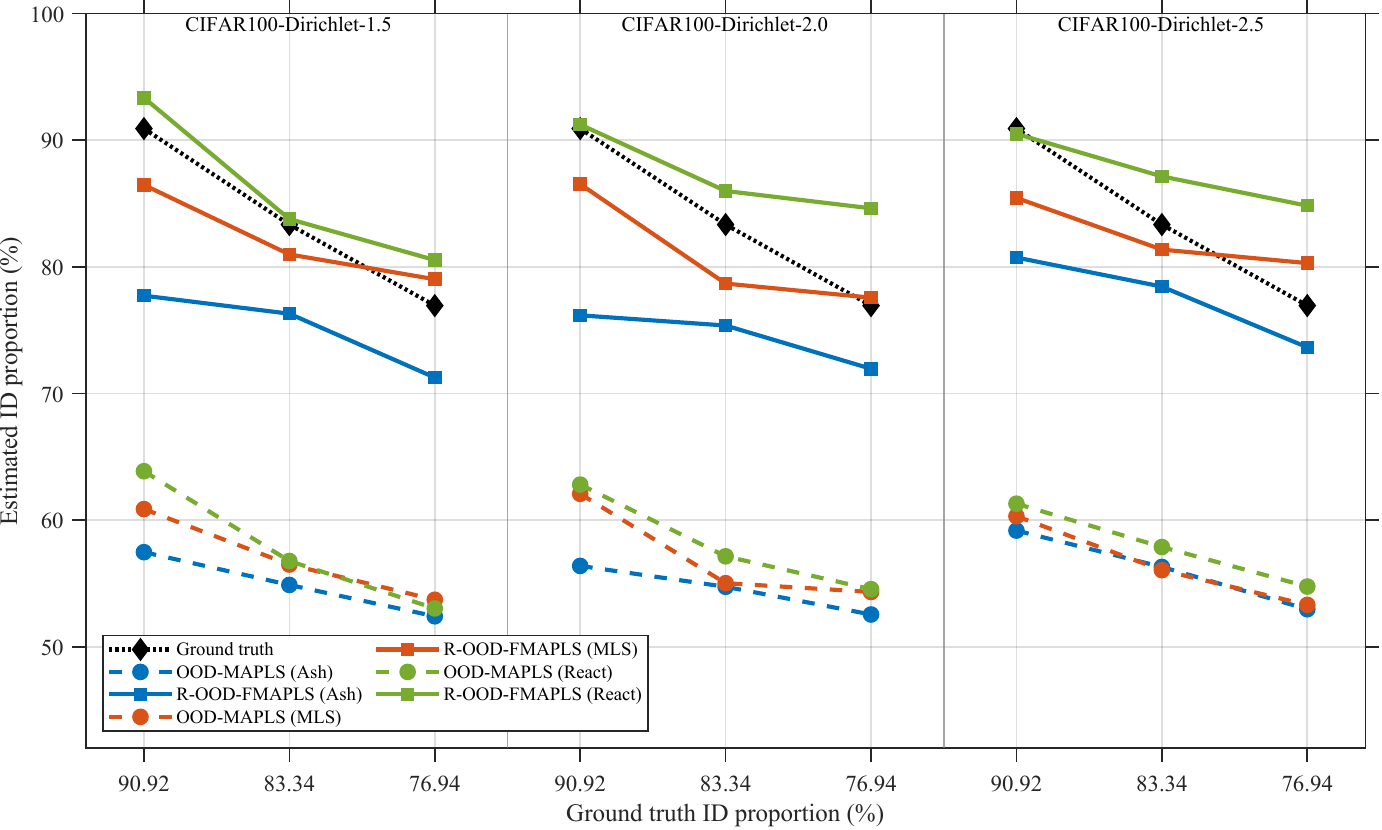}%
    \label{Fig5_first}}
    \hfil
    \subfloat[]{\includegraphics[width=3.5in]{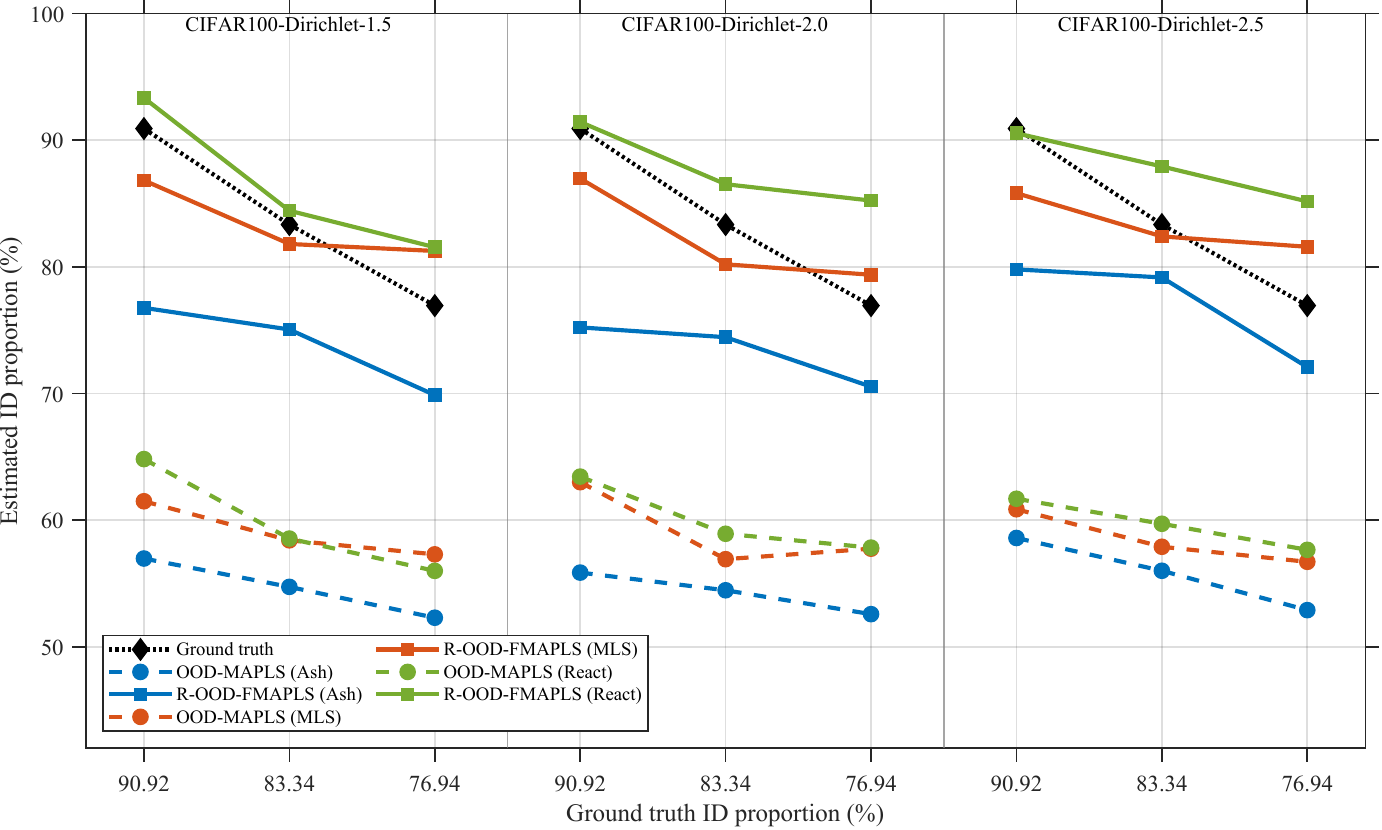}%
    \label{Fig5_second}}
    \vspace{-6pt}
    \caption{ID proportion estimation on CIFAR100 under Dirichlet test priors with different $\bm{\alpha}_{\text{test}}$ and OOD ratios. The results are evaluated using Ash, MLS, and ReAct as ID/OOD scoring methods. (a)~Near-OOD samples. (b)~Far-OOD samples.}
    \label{Figure5}
    \vspace{-15pt}
\end{figure*}

Figs.~\ref{Figure4} and~\ref{Figure5} compare the estimated ID proportions of OOD-MAPLS and the proposed R-OOD-FMAPLS under shuffled long-tail and Dirichlet distributed label shifts, respectively. The ground truth ID proportions are set to 90.92\%, 83.34\%, and 76.94\%, corresponding to OOD ratios of 0.1, 0.2, and 0.3. As shown in Fig.~\ref{Figure4}, both methods generally capture the decreasing trend in the true ID proportion on CIFAR10. However, OOD-MAPLS tends to overestimate the ID proportion, particularly as the OOD contamination level increases. In comparison, R-OOD-FMAPLS generally provides estimates closer to the ground truth across different test imbalance ratios and ID/OOD scoring methods. This improvement indicates that incorporating adaptive Dirichlet regularization enables the prior distribution to better accommodate changes in the long-tail test time ID/OOD composition, thereby reducing the estimation bias introduced by the non-adaptive Bayesian formulation.

Fig.~\ref{Figure5} further evaluates the ID proportion estimation performance on CIFAR100 under Dirichlet distributed label shifts with different concentration parameters $\bm{\alpha}_{\text{test}}$\footnote{We set test data Dirichlet hyperparameter $\bm{\alpha}_{\text{test}}$ identical across all dimensions for simplicity.}. Compared with long-tailed label shift setting, the estimated ID proportions exhibit greater fluctuations across different ID/OOD scoring methods. This behavior associates with the increased uncertainty in the test time ID class prior composition, where the Dirichlet distributed priors introduce heterogeneous class frequencies and complicate the separation of ID prior changes from OOD contamination. In both near- and far-OOD settings, OOD-MAPLS consistently underestimates the ID proportion, producing estimates of approximately 52\%–65\% despite the ground truth values ranging from 76.94\% to 90.92\%. In contrast, R-OOD-FMAPLS substantially reduces this estimation bias and more closely follows the decreasing trend of the true ID proportion as the OOD ratio increases. Overall, the results suggest that adaptively updating the Dirichlet hyperparameters can alleviate the systematic estimation bias associated with non-adaptive Bayesian formulations under Dirichlet label shift.

\subsection{Ablation study} \label{Section 5-3}
Table~\ref{Table 4} presents an ablation study on CIFAR100 under shuffled long-tail test priors, evaluating the contributions of open-set modeling, Dirichlet prior regularization, and adaptive Dirichlet hyperparameter updating. While MAPLS and FMAPLS improve ID prior estimation over the Baseline model, they are unable to estimate the ID proportion. OOD-maximum likelihood estimation (OOD-MLE) fixes all Dirichlet hyperparameters to one ($\bm{\alpha}=\bm{1}$), reducing MAP estimation to MLE. Its average ID prior estimation KL divergences are 0.354 and 0.489 under near- and far-OOD settings, respectively, whereas OOD-MAPLS reduces them to 0.151 and 0.233 through Dirichlet prior regularization. With adaptive Dirichlet hyperparameter updating, R-OOD-FMAPLS further reduces these values to 0.141 and 0.218, corresponding to improvements of approximately 6.5\% in both settings. For ID proportion estimation, given the ground truth of 71.44\%, R-OOD-FMAPLS reduces the mean absolute estimation errors from 20.08 to 5.34 percentage points under near-OOD and from 16.97 to 5.96 under far-OOD, compared with OOD-MAPLS. The ablation study confirms that both Dirichlet prior regularization and dynamic hyperparameter adaptation are essential for robust and accurate estimation under reference open-set label shift.

\begin{table*}[!t]
\centering
% \vspace{-20pt}
\caption{Ablation studies on shuffled long-tail CIFAR100 dataset with $\zeta_t=30$, near- and far-OOD data, and ground truth test ID proportion $\rho_t^*=71.44\%$ (test OOD ratio is 0.4).}
\vspace{-5pt}
{\normalsize
\setlength{\tabcolsep}{1.6pt}
\renewcommand{\arraystretch}{1.1}
\begin{tabular}{ccccccccc}
\toprule
\multirow{2}{*}{Configuration} & \multirow{2}{*}{\makecell{Open-set\\setting}} & \multirow{2}{*}{\makecell{Dirichlet\\prior}} & \multirow{2}{*}{\makecell{$\bm{\alpha}$\\adaptive}} & \multirow{2}{*}{\makecell{ID/OOD\\classifier}} & \multicolumn{2}{c}{Near-OOD} & \multicolumn{2}{c}{Far-OOD} \\
\cmidrule(lr){6-7}
\cmidrule(lr){8-9}
& & & &
& {ID prior KL $\downarrow$}
& {ID proportion (\%)}
& {ID prior KL $\downarrow$}
& {ID proportion (\%)} \\
\midrule
Baseline & \XSolidBrush & \XSolidBrush & \XSolidBrush & \textbf{\textendash\textendash} & 0.365 & 50.00 & 0.365 & 50.00 \\
MAPLS & \XSolidBrush & \Checkmark & \XSolidBrush & \textbf{\textendash\textendash} & 0.166 & \textbf{\textendash\textendash} & 0.249 & \textbf{\textendash\textendash} \\
FMAPLS & \XSolidBrush & \Checkmark & \Checkmark & \textbf{\textendash\textendash} & 0.161 & \textbf{\textendash\textendash} & 0.249 & \textbf{\textendash\textendash} \\
\multirow{3}{*}{OOD-MLE} & \multirow{3}{*}{\Checkmark} & \multirow{3}{*}{\XSolidBrush} & \multirow{3}{*}{\XSolidBrush}
& Ash   & 0.354 & 51.21 & 0.472 & 52.08 \\
& & & & MLS   & 0.368 & 50.44 & 0.508 & 54.79 \\
& & & & React & 0.341 & 53.44 & 0.487 & 58.55 \\

\multirow{3}{*}{OOD-MAPLS} & \multirow{3}{*}{\Checkmark} & \multirow{3}{*}{\Checkmark} & \multirow{3}{*}{\XSolidBrush}
& Ash   & 0.154 & 51.46 & 0.216 & 52.18 \\
& & & & MLS   & 0.147 & 50.46 & 0.236 & 54.69 \\
& & & & React & 0.151 & 52.15 & 0.248 & 56.53 \\

\multirow{3}{*}{\textbf{R-OOD-FMAPLS}} & \multirow{3}{*}{\Checkmark} & \multirow{3}{*}{\Checkmark} & \multirow{3}{*}{\Checkmark}
& Ash   & \textbf{0.145} & \textbf{72.66} & \textbf{0.213} & \textbf{71.49} \\
& & & & MLS   & \textbf{0.134} & \textbf{74.52} & \textbf{0.216} & \textbf{76.68} \\
& & & & React & \textbf{0.144} & \textbf{83.15} & \textbf{0.226} & \textbf{84.02} \\
\bottomrule
\end{tabular}
}
\label{Table 4}
\vspace{-12pt}
\end{table*}

\section{Conclusion and Future Work} \label{Section 6}
In this paper, we proposed R-OOD-FMAPLS, an adaptive Bayesian framework for jointly estimating test time ID class priors and the overall ID proportion under reference open-set label shift. By integrating the observations from an ID classifier and an ID/OOD classifier, the proposed method employs a high-dimensional Dirichlet distribution to characterize the unknown test time priors and dynamically updates both the prior probabilities and their associated hyperparameters through a MAP-EM procedure. To address the computational complexity and unboundedness of Dirichlet hyperparameter optimization, we analyzed the asymptotic maximizing ray of $\bm{\alpha}$ update function and further developed a LSF-based update scheme that enables efficient closed-form adaptation with controlled prior concentration. In addition, we theoretically investigated the sensitivity of the proposed estimator to reference-test OOD distribution mismatch and derived Wasserstein distance-based upper bounds for the estimated priors. Extensive experiments on CIFAR10 and CIFAR100 with near- and far-OOD samples demonstrated that R-OOD-FMAPLS consistently reduces ID prior estimation errors compared with existing methods and improves ID proportion estimation under various label shift conditions.

Our future work will focus on two main directions: First, our framework is formulated under the reference open-set label shift setting, which assumes that the class-conditional distribution $P(\bm{X}|\bm{Y})$ remains unchanged for the OOD class. However, reference OOD mismatch can introduce systematic bias into ID proportion estimation, since the test time OOD samples may differ from the reference OOD samples used to train the ID/OOD classifier. An important next step is to extend the method to more realistic open-set settings, as defined in \cite{Garg2022}, where the term $P_t(x_i|y_i=K+1)$ will be non-identifiable. Second, the current method processes batch data in an offline manner. However, in real-world applications, devices are often constrained by capacity, memory, and energy, and may therefore require streaming data processing \cite{Xie2021, Olfat2017}. It is necessary to develop an online variant that can adaptively and incrementally update the probabilities and their corresponding parameters.

{\appendices
\section{Proof of complete-data logarithm posterior expectation and posterior responsibilities}
\label{Appendix-1}
For the \textbf{E step}, the expectation of complete-data logarithm posterior function conditioned on $\bm{\pi}^{(t)}$ at $t$-th iteration can be expressed as:
\begin{align}
    \label{App1}
    &\log P(\boldsymbol{\pi}|\boldsymbol{X}_t, \boldsymbol{Y}_t;\boldsymbol{\alpha})=\log\Big(\frac{1}{Z}\mathrm{Dir}(\bm{\pi}; \bm{\alpha})\Big) \\
    &+\log\Bigg(\prod_{i=1}^{N}\prod_{j=1}^{K}\big[P_s(x_i|y_i=j)\pi_j\big]^{\delta(y_i=j)} \nonumber \\
    &\times\big[P_s(x_i|y_i=K+1)\pi_{K+1}\big]^{\delta(y_i=K+1)}\Bigg) \nonumber \\
    &=\log\Big(\frac{1}{Z}\mathrm{Dir}(\bm{\pi}; \bm{\alpha})\Big) \nonumber \\
    &+\sum_{i=1}^{N}\Big[\sum_{j=1}^{K}\delta(y_i=j)\log\big[ P_s(x_i|y_i=j)\pi_j\big] \nonumber \\
    &+\delta(y_i=K+1)\log \big[P_s(x_i|y_i=K+1)\pi_{K+1}\big]\Big] \nonumber \\
    &=C+\log\big(\mathrm{Dir}(\bm{\pi}; \bm{\alpha})\big) \nonumber \\
    &+\sum_{i=1}^{N}\Big[\sum_{j=1}^{K}\delta(y_i=j)\log\pi_j+\delta(y_i=K+1)\log\pi_{K+1}\Big] \nonumber
\end{align}
\begin{align}
    \label{App2}
    &\mathbb{E}_{\bm{Y}|\bm{X},\bm{\pi}^{(t)}}\log P(\boldsymbol{\pi}|\boldsymbol{X}_t, \boldsymbol{Y}_t;\boldsymbol{\alpha})=C+\log\Big(\mathrm{Dir}(\bm{\pi}; \bm{\alpha})\Big) \\
    &+\sum_{i=1}^{N}\Big[\sum_{j=1}^{K}\mathbb{E}_{\bm{Y}|\bm{X},\bm{\pi}^{(t)}}\big[\delta(y_i=j)\log\pi_j\big] \nonumber \\
    &+\mathbb{E}_{\bm{Y}|\bm{X},\bm{\pi}^{(t)}}\big[\delta(y_i=K+1)\log\pi_{K+1}\big]\Big] \nonumber \\
    &=C+\underbrace{\log\frac{\Gamma(\sum_{k=1}^{K+1}\alpha_k)}{\prod_{k=1}^{K+1}\Gamma(\alpha_k)}+\sum_{j=1}^{K+1}(\alpha_j-1)\log\pi_j}_{\text{Dirichlet prior contribution}} \nonumber \\
    &+\sum_{i=1}^{N}\sum_{j=1}^{K}\underbrace{P_t(y_i=j|x_i;\bm{\pi}^{(t)})\log\pi_j}_{\text{ID data contribution}} \nonumber \\
    &+\sum_{i=1}^{N}\underbrace{P_t(y_i=K+1|x_i;\bm{\pi}^{(t)})\log\pi_{K+1}}_{\text{OOD data contribution}} \nonumber
\end{align}

Consider an ID/OOD classifier $h(x_i)=P_s(B_s=1|x_i)$ and the trained ID classifier $f_j(x_i)=P_s(y_i=j|x_i,B_s=1)$, we can derive the following equations:
\begin{align}
    \label{App3}
    1-h(x_i)=P_s(B_s=0|x_i)=P_s(y_i=K+1|x_i)
\end{align}
\vspace{-15pt}
\begin{align}
    \label{App4}
    &P_s(y_i=j|x_i)=P_s(y_i=j|B_s=0,x_i)P_s(B_s=0|x_i) \\
    &+P_s(y_i=j|B_s=1,x_i)P_s(B_s=1|x_i) \nonumber \\
    &=0+h(x_i)P_s(y_i=j|x_i,B_s=1)=h(x_i)f_j(x_i) \nonumber
\end{align}
\vspace{-15pt}
\begin{align}
    \label{App5}
    &P_t(x_i|y_i=j)=P_s(x_i|y_i=j) \\
    &=\frac{P_s(y_i=j|x_i)P_s(x_i)}{P_s(y_i=j)}=P_s(x_i)\frac{h(x_i)f_j(x_i)}{\rho_s\varepsilon_j} \nonumber
\end{align}
\vspace{-15pt}
\begin{align}
    \label{App6}
    &P_t(x_i|y_i=K+1)=P_s(x_i|y_i=K+1) \\
    &=\frac{P_s(y_i=K+1|x_i)P_s(x_i)}{P_s(y_i=K+1)}=P_s(x_i)\frac{1-h(x_i)}{1-\rho_s} \nonumber
\end{align}
}

Based on the derivation of Eq.~(\ref{App5}), we can rewrite the equation of $P_t(y_i=j|x_i;\bm{\pi}^{(t)})$ for $j\in\{1,2,...,K\}$ as:
\begin{align}
    \label{App7}
    &P_t(y_i=j|x_i;\bm{\pi}^{(t)})=\frac{P_t(y_i=j,x_i|\bm{\pi}^{(t)})}{P_t(x_i|\bm{\pi}^{(t)})} \\
    &=\frac{P_t(x_i|y_i=j,\bm{\pi}^{(t)})P_t(y_i=j|\bm{\pi}^{(t)})}{\sum_{j=1}^KP_t(x_i,y_i=j|\bm{\pi}^{(t)})+P_t(x_i,y_i=K+1|\bm{\pi}^{(t)})} \nonumber \\
    % &=\frac{\pi_j^{(t)}P_s(x_i)\frac{h(x_i)f_j(x_i)}{\rho_s\varepsilon_j}}{\sum_{j=1}^KP_t(y_i=j|\bm{\theta}^{(t)})P_t(x_i|y_i=j,\bm{\theta}^{(t)})+P_t(y_i=K+1|\bm{\theta}^{(t)})P_t(x_i|y_i=K+1,\bm{\theta}^{(t)})} \nonumber \\
    &=\frac{\pi_j^{(t)}P_s(x_i)\frac{h(x_i)f_j(x_i)}{\rho_s\varepsilon_j}}{\sum_{j=1}^K\pi_j^{(t)}P_s(x_i)\frac{h(x_i)f_j(x_i)}{\rho_s\varepsilon_j}+\pi_{K+1}^{(t)}P_s(x_i)\frac{1-h(x_i)}{1-\rho_s}} \nonumber \\
    &=\frac{\frac{\pi_j^{(t)}}{\rho_s\varepsilon_j}h(x_i)f_j(x_i)}{\sum_{j=1}^K\frac{\pi_j^{(t)}}{\rho_s\varepsilon_j}h(x_i)f_j(x_i)+\frac{\pi_{K+1}^{(t)}}{1-\rho_s}(1-h(x_i))}=\pi_j^{(t)}B_{i,j}^{(t)} \nonumber
\end{align}

Based on Eq.~(\ref{App6}), we can rewrite $P_t(y_i=K+1|x_i;\bm{\pi}^{(t)})$ when $j=K+1$ as:
\begin{align}
    \label{App8}
    &P_t(y_i=K+1|x_i;\bm{\pi}^{(t)})=\frac{P_t(y_i=K+1,x_i|\bm{\pi}^{(t)})}{P_t(x_i|\bm{\pi}^{(t)})} \\
    &=\frac{P_t(x_i|y_i=K+1,\bm{\pi}^{(t)})P_t(y_i=K+1|\bm{\pi}^{(t)})}{P_t(x_i|\bm{\pi}^{(t)})} \nonumber \\
    &=\frac{\frac{\pi_{K+1}^{(t)}}{1-\rho_s}(1-h(x_i))}{\sum_{j=1}^K\frac{\pi_j^{(t)}}{\rho_s\varepsilon_j}h(x_i)f_j(x_i)+\frac{\pi_{K+1}^{(t)}}{1-\rho_s}(1-h(x_i))}=\pi_{K+1}^{(t)}B_{i,K+1}^{(t)} \nonumber
\end{align}

% \begin{IEEEbiography}[{\includegraphics[width=1in,height=1.25in,clip,keepaspectratio]{fig1.png}}]{IEEE Publications Technology Team}
% In this paragraph you can place your educational, professional background and research and other interests.\end{IEEEbiography}

\end{document}